\documentclass[letterpaper]{article} 
\usepackage{aaai2027}  
\usepackage[hyphens]{url}  
\usepackage{graphicx} 
\usepackage{natbib}  
\usepackage{caption} 
\usepackage{algorithm}
\usepackage{algorithmic}

\usepackage{booktabs}
\usepackage{amsmath}
\usepackage{amssymb}

\title{CogSpace: Unleashing Spatial Intelligence in MLLMs via~Decoupled~Cognitive~Agent}
\author{Haolin Yu, Yingming Li\corresponding}
\affiliations{
    College of Information Science \& Electronic Engineering, Zhejiang University, China\\
    \{haolinyu,yingming\}@zju.edu.cn
}

\begin{document}

\maketitle

\begin{abstract}
Building upon Multimodal Large Language Models (MLLMs), visual agents have attracted much attention in the 3D spatial intelligence research community. However, existing works typically expose low-level computer vision APIs and complex geometric calculations directly to MLLMs, resulting in severe coupling among perception, reasoning, and computation, and thus limiting generalization performance. To address this challenge, we propose an agent framework CogSpace that adopts a deep decoupling scheme and fundamentally aligns with processes of human spatial cognition. In particular, we first introduce \textit{Spatial Mirror}, an external, interactively constructed metric-level 3D representation module that explicitly simulates human mental modeling to provide a globally consistent physical foundation. Furthermore, we design a suite of \textit{spatial cognitive primitives} that abstract away low-level geometric operations and form the required spatial abilities for subsequent reasoning. This empowers the agent to formulate logical planning as programmatic pseudocode in a manner more closely aligned with human cognitive logic, while deterministic computation is delegated to an execution engine. Experiments across seven benchmarks demonstrate that CogSpace, equipped with a novel motion-aware spatially uniform keyframe sampling strategy for optimal multi-view observation, achieves SOTA or highly competitive results, with gains on several evaluated spatial reasoning tasks.
\end{abstract}

\begin{links}
    \link{Code}{https://github.com/fhfjsd1/CogSpace}
\end{links}

\begin{figure}[!t]
  \centering
  \includegraphics[width=\linewidth]{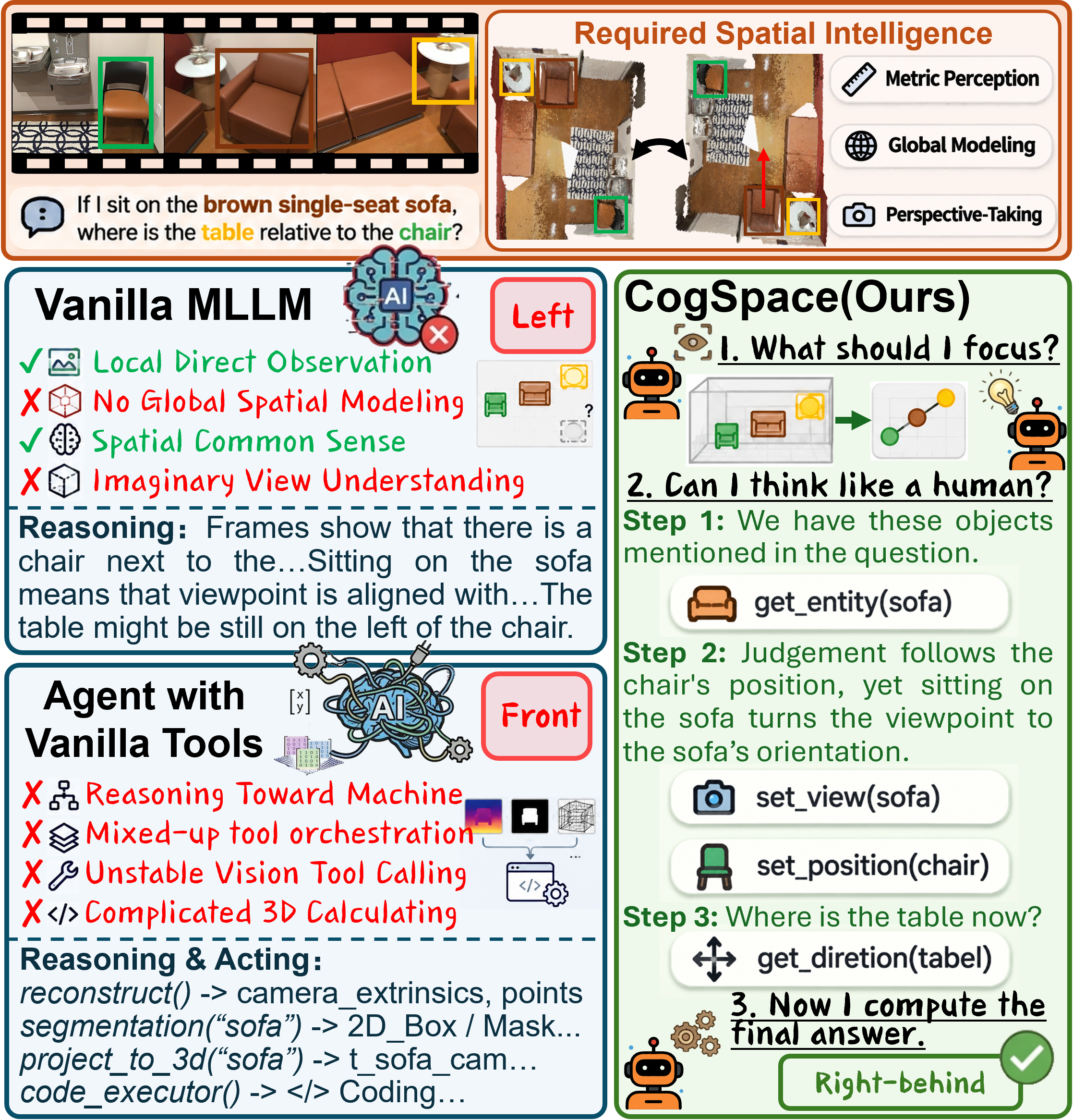}
  \caption{Comparison of spatial reasoning paradigms. (Left-Top) Vanilla MLLMs excel at language semantics but hallucinate global spatial configurations due to flawed implicit mental modeling under imaginary views. (Left-Bottom) Agents with vanilla tools directly expose low-level computer vision APIs to the model, leading to a severe coupling of perception, reasoning, and computation with chaotic logic. (Right) CogSpace(Ours) achieves deep decoupling so that the agent can focus purely on human-like logical planning via procedural pseudocode.}
  \label{fig:teaser}
\end{figure}

\section{Introduction}
\label{sec:introduction}

Humans can efficiently construct an understanding of 3D space from limited visual observations, such as inferring relative relationships and distances between objects, or imagining perspective transformations. This capability is typically referred to as \textit{spatial cognition} in cognitive psychology \cite{waller2013handbook,newcombe2024spatial}. Although Vision-Language Models (VLMs) \cite{bai2025qwen3vltechnicalreport,openai2024arxivprepr} have made significant leaps in 2D visual and language intelligence, endowing them with human-like visual-spatial abilities---\textit{spatial intelligence}---remains a challenge \cite{ma20252025ieeecv,yang20252025ieeecv,ma2026real3dqa}.

Existing research generally attributes this bottleneck to the 3D data scarcity and representation mismatch \cite{li2025arxivprepra,huang2025arxivprepr,zheng20252025ieeecv,wu2025arxivpreprb}. Specifically, the visual encoders of mainstream Multimodal LLMs (MLLMs) are pre-trained on massive 2D image-text pairs \cite{radford2021icml,tschannen2025arxivprepr}. Such a mechanism excels at probabilistic high-level semantic extraction but discards continuous geometric structures \cite{liu2025arxivprepra,chen2025arxivpreprc}. Therefore, mainstream methods typically follow two paradigms. The first is end-to-end training, which attempts to align explicit or implicit 3D representations (e.g., point clouds, depth maps, or multi-view geometric features \cite{wang20252025ieeecv}) with the latent space of MLLMs \cite{chen2025arxivpreprb,zhu20252025ieeecv,wu2025arxivpreprb,huang2025arxivprepr}. This approach not only relies on expensive 3D-language alignment data but also faces the aforementioned representation mismatch when using discrete language symbols to supervise and fit continuous, dense geometric spaces. Consequently, models tend to learn statistical ``co-occurrences'' rather than actual ``geometry'' \cite{ma2026real3dqa,liu2025arxivprepra}. The second paradigm explores agent-based and tool-invocation approaches, utilizing external 3D tools to acquire spatial information and augment the reasoning process \cite{wu2025arxivprepra,cheng2024advancesin,luo2026arxivprepr,zantout20252025ieeers}. However, these methods typically expose low-level computer vision and geometric computation APIs (e.g., 3D reconstruction, projection, rendering, and optical flow) directly to the agent. These designs force the model to simultaneously handle visual understanding, high-level logical planning, and 3D geometric numerical calculating, leading to a severe coupling of perception, reasoning, and computation.

Our findings reveal that such severe coupling would inevitably constrain the intrinsic highly robust, human-level spatial common sense of current MLLMs for reasoning in two main aspects: 1) \textit{Perception-Reasoning Coupling obstructs spatial mental modeling}. For instance, in the task shown in Figure~\ref{fig:teaser}, a vanilla MLLM \cite{openai2025gpt5} correctly infers the reasoning plan (e.g., knowing that sitting on the sofa means that the viewpoint is aligned with the sofa's orientation). Nevertheless, under this counterfactual observation condition, it fails to implicitly construct a comprehensive scene with global geometric consistency within its latent space based on direct observations, thus disrupting spatial reasoning, which is exactly a critical human capability \cite{yin2025arxivprepr,lee20252025ieeecv}. 2) \textit{Computation-Reasoning Coupling deviates from human cognitive logic}. Concretely, agents are required not only to understand and orchestrate complex visual tools but also to implement 3D geometric matrix calculation, while recent studies have revealed weaknesses of LLMs in 3D geometric programming \cite{li2026arxivprepr}. In contrast, humans do not consciously invoke matrix calculations to imagine a perspective.

These insights enlighten us: \textbf{How can we empower MLLMs to leverage their spatial common sense to perform spatial reasoning as humans do?} To address this challenge, this paper proposes CogSpace, a spatial reasoning agent framework. The intuitive motivation of our approach lies in the deep decoupling of perception, reasoning, and computation, enabling the agent to focus solely on spatial concepts just like humans do, as shown in the right part of Figure~\ref{fig:teaser}. In the perception stage, we address not only how spatial information is acquired but, more importantly, how to establish a cross-modal, globally consistent spatial representation module that supports subsequent dynamic reasoning and interaction. To this end, we introduce the Spatial Mirror---an external, manipulable, metric-level 3D representation module that explicitly simulates human spatial mental modeling \cite{yin2025arxivprepr,lee20252025ieeecv}. It is interactively and iteratively constructed and refined by 3D visual expert models and the agent, where dense and complex observations are processed centrally and stored entirely within the Spatial Mirror, which is isolated from the context. In the reasoning stage, we propose a suite of spatial cognitive primitives more aligned with human cognitive logic, utilizing abstract cognitive concepts to replace crudely encapsulated visual models and geometric computation APIs. This serves as an abstract interface interacting with the Spatial Mirror, simulating a series of actions in human mental imagery \cite{sep-mental-imagery,cole2022return}, allowing the agent to concentrate on high-level planning, and realizing the true decoupling of reasoning and computation. Furthermore, we constrain the agent's reasoning process to the generation of logical pseudo-code with primitive composition, while the implementation and deterministic geometric computations are delegated to an independent execution engine. In addition, we observe that video data naturally provide multi-view information for 3D spatial understanding, yet its redundancy and non-uniform motion can hinder performance. Therefore, we propose a motion-aware spatially uniform keyframe sampling strategy based on camera motion, which enhances viewpoint coverage while reducing redundant inputs, establishing a more stable visual foundation for subsequent spatial modeling. Extensive experiments demonstrate that our agent architecture CogSpace achieves state-of-the-art (SOTA) or highly competitive results across seven spatial intelligence benchmarks encompassing various task formats and input modalities.

In summary, our main contributions are as follows:
\begin{itemize}
    \item We propose a multimodal agent framework tailored for spatial reasoning. By thoroughly decoupling perception, reasoning, and computation, our framework enables MLLMs to focus strictly on high-level logical reasoning based on cognitive concepts.
    \item We design an external, manipulable, metric-level 3D representation module---Spatial Mirror---and its interactive construction mechanism to simulate human mental imagery, establishing a cross-modal, globally consistent physical foundation for subsequent reasoning.
    \item We introduce a suite of spatial cognitive primitives more aligned with human cognitive psychology. Simultaneously, we reconstruct complex spatial reasoning into a procedural, deterministic computation process, enhancing the stability and verifiability of reasoning.
    \item We propose a generic motion-aware video keyframe sampling strategy---spatially uniform sampling---to construct a superior multi-view observation set.
\end{itemize}

\section{Related Work}
\label{sec:related_work}

\subsection{Spatial Intelligence in VLMs}

VLMs \cite{zhu2025arxivprepra,bai2025qwen3vltechnicalreport,comanici2025gemini25pushingfrontier} have demonstrated capabilities approaching general intelligence in language and 2D vision. This progress naturally raises a critical question: can the intelligence possessed by these general VLMs be elevated to 3D space? Recent studies actually offer a pessimistic outlook \cite{jia2025arxivprepr,yang20252025ieeecv,ma2026real3dqa}. To address this challenge, early works attempted to directly encode explicit 3D representations such as point clouds \cite{xu2024computervi,chen2024advancesin,thai20252025ieeecv}. Subsequent research explored incorporating explicit 3D information into 2D visual tokens and aligning them \cite{wang2025arxivprepra,zheng20252025ieeecv,chen2025arxivpreprb,zhu20252025ieeecv}. Inspired by feed-forward 3D reconstruction models \cite{wang20252025ieeecv,wang2026pi3permutationequivariantvisualgeometry}, more recent efforts have sought to introduce implicit 3D spatial tokens directly into VLMs \cite{huang2025arxivprepr,wu2025arxivpreprb,chen2025arxivpreprb,xu2025arxivprepr}. Furthermore, a substantial body of work follows the general construction paradigm of current VLMs, aiming to enhance spatial capabilities through data curation, task design, reinforcement learning, or dedicated prompt engineering, treating 3D information as an inductive bias implicit within the data and reasoning processes \cite{cheng2025arxivprepr,qi2025arxivprepr,ouyang2025arxivprepr,li2025arxivprepra,tang2026proceeding,zhang2025arxivpreprb}. All the aforementioned methods strive to embed various 3D spatial capabilities into models through parameter optimization. However, their generalization performance remains constrained by their reliance on specialized data and targeted task designs. In contrast to forcibly coupling 3D capabilities with VLMs, we propose decoupling 3D processing from the VLMs responsible for understanding and reasoning. Through an agentic paradigm, our approach yields more significant and broader performance improvements while offering enhanced interpretability.

\subsection{Visual Agents with Tool Calling}

The remarkable planning and reasoning capabilities of VLMs have greatly catalyzed the development of intelligent agents \cite{wu2025arxivprepr,su2025arxivprepr,chen20252025ieeecv,zhao2025arxivprepra,zheng2025deepeyes}. By introducing task decomposition, iterative reasoning, and tool invocation mechanisms, these agents consistently demonstrate significantly enhanced performance in solving long-horizon \cite{chen2024advancesina} and complex reasoning problems \cite{zhao2025arxivprepr}. To bolster the capability of VLMs on computer vision tasks, several approaches encapsulate visual foundation models as tool functions \cite{han2025arxivprepr,wu2025arxivprepra,cheng2024advancesin,yao2025arxivprepr}, guiding the model to complete cross-modal tasks using natural language prompts via predefined workflows or the ReAct \cite{00062023iclr} paradigm. To transcend the constraints of natural language reasoning, other methods rely on Domain-Specific Languages \cite{hsu2023advancesin} to provide more powerful logical orchestration. Furthermore, visual program generation has emerged as a distinct, logically structured agentic paradigm \cite{marsili20252025ieeecv,gupta20232023ieeecv,marsili2025arxivprepr,luo2026arxivprepr,zhao2025arxivprepra}. It utilizes an LLM to directly generate executable code, thus translating tool combinations into rigorous programming control flows. Recent works have begun to extend this paradigm to 3D spatial reasoning \cite{chen2025arxivprepra,marsili20252025ieeecv,luo2026arxivprepr,han2025arxivprepr}. However, the tools provided by existing 3D visual agents predominantly consist of raw computer vision APIs and low-level mathematical calculation primitives, where the agent occasionally relies on reinforcement learning to mitigate unstable tool usage \cite{han2025arxivprepr,zhou2025arxivprepr,marsili2025arxivprepr}. Additionally, related works \cite{luo2026arxivprepr,zhang2026arxivprepr,zhang2025arxivpreprb,yin2025arxivprepr,zhu2025arxivprepr} depend on the structured prompts or rendering point clouds from 3D to 2D images to utilize spatial information, which is inefficient and prone to hallucinations. In contrast, our method empowers VLMs to intuitively plan and reason in space like humans do, while being firmly grounded by an external spatial modeling foundation.

\section{Methodology}
\label{sec:methodology}

\begin{figure*}[t]
  \centering
  \scalebox{1}[1]{\includegraphics[width=\linewidth]{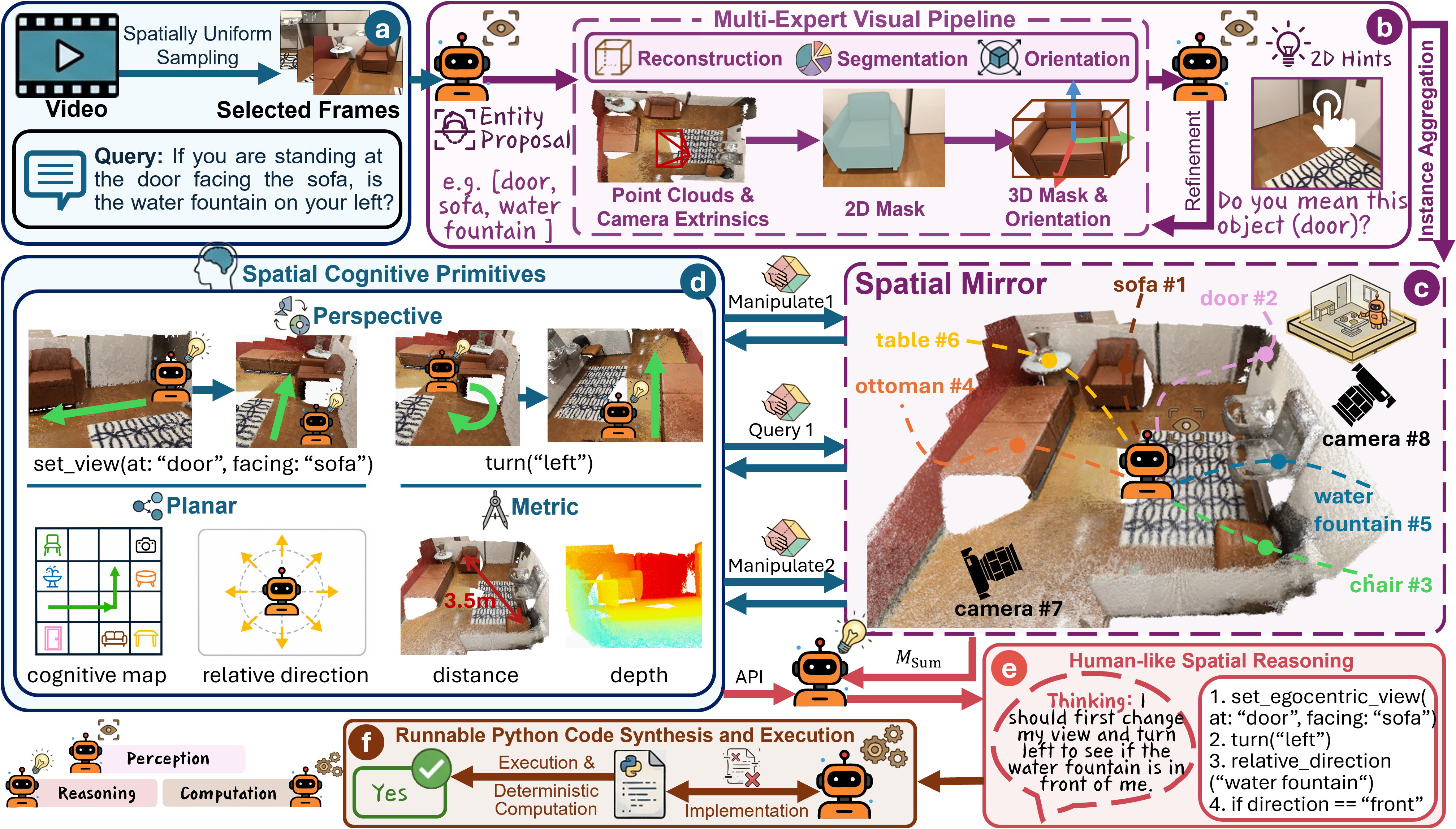}}
  \caption{Overview of CogSpace. The framework systematically decouples spatial reasoning into three stages. (a--c) Perception: Given vision inputs, visual expert models extract dense scene features to construct the Spatial Mirror. (d--e) Reasoning: Acting purely as a high-level cognitive planner, the agent utilizes the Spatial Cognitive Primitives to generate Python-like pseudocode, simulating human spatial mental imagination without engaging in geometric calculating. (f) Computation: A code agent seamlessly implements and runs the program to yield deterministic and verifiable results.}
  \label{fig:pipeline}
\end{figure*}

\subsection{Interactively Constructed Spatial Mirror}

\textbf{How can 3D physical information be modeled and utilized?} Prior work either feeds 3D information directly into MLLMs or compresses it into flat textual/visual prompts. Both are inefficient and hallucination-prone, and MLLMs struggle to maintain globally consistent spatial modeling across frames \cite{liu20252025ieeecv,yang20252025ieeecv}. For an agent interacting with a complex 3D world, the priority is how physical information is abstracted, organized and integrated into downstream reasoning.

To this end, we propose a structured, externalized intermediate spatial representation module---\textbf{Spatial Mirror} $\mathcal{M}$, as shown in Figure~\ref{fig:pipeline}(\textit{c}). It explicitly simulates the human cognition process of mental imagery. It encapsulates globally consistent and rich geometric attributes of relevant entities, yet remains completely isolated from the context window. Furthermore, it can be dynamically queried or manipulated via rich spatial cognitive primitives (see next section) as an interface to support downstream reasoning. Crucially, $\mathcal{M}$ is populated through an interactive Proposal--Execution--Feedback loop between the agent and a multi-expert visual pipeline, with only intuitive semantics and 2D visual interactions.

\textbf{Perception Proposal and Refinement Loop} Given a complex query, the agent issues a directive $OP_{\textit{perceive}}(E, \mathcal{H})$ to initiate the parsing of the physical environment, specifying target entities $E$ (object categories or camera viewpoints) and optional 2D spatio-temporal visual prompts $\mathcal{H}=\langle\mathcal{F}_{idx}, \mathbf{p}_{2d}\rangle$ (target frame index and 2D point prompts). Critically, to address the open-world challenges of real scenes, this proposal process features an adaptive feedback and refinement loop. For instance, if obscure or composite targets cause a missed detection, the agent can leverage its zero-shot image understanding capabilities to directly provide 2D point prompts $\mathbf{p}_{2d}$ for guided recall. When faced with multi-instance disambiguation, the system reprojects candidate 3D bounding boxes back to 2D, allowing the agent to re-observe and arbitrate. The loop repeats until every $e \in E$ has a resolved 3D record in $\mathcal{M}$. The stage then outputs a compact summary $\mathcal{M}_{sum}$---a list of available entities---which is the only part of $\mathcal{M}$ the agent reads.

\textbf{Multi-Expert Visual Pipeline} Guided by the perception proposal $OP_{\textit{perceive}}(E, \mathcal{H})$, the underlying visual expert pipeline---comprising a comprehensive suite of models spanning from 3D reconstruction, open-vocabulary segmentation, orientation estimation, to metric depth estimation---seamlessly takes over all burdensome perception tasks. Leveraging multi-view geometric constraints, the system back-projects 2D masks into 3D space to achieve global aggregation of the same instances, automatically inferring the absolute poses and bounding boxes of the entities. All outputs are written as structured fields in $\mathcal{M}$, keeping the low-level computations strictly isolated from the agent.

\subsection{Programmatic Reasoning and Computation via Spatial Cognitive Primitives}
\label{subsec:cognitive_primitives}

Conventional VLMs severely lack exact physical geometric constraints within their latent space and mainly rely on their native language reasoning, significantly exacerbating hallucinations. To counter this, recent research on spatial agents \cite{wu2025arxivprepra,han2025arxivprepr} has trended toward exposing generic 3D geometry and vision APIs (e.g., projection, optical flow) directly to the VLMs to seek deterministic geometric constraints. However, this paradigm forces the model to interleave high-level ``what to solve'' action planning and low-level ``how to compute'' geometric orchestration within a process that performs machine-oriented computation. We instead let the agent reason using intuitive, human-centric cognitive concepts.

To fully leverage the MLLM’s inherent spatial common sense and bridge the gap between semantics and geometry, we propose a new paradigm: cognitive program synthesis and execution. At the heart of this approach is a suite of \textbf{Spatial Cognitive Primitives ($\mathcal{P}_c$)}, specifically engineered to align with the human cognition rather than rigid machine logic. Formally, the system models the reasoning task as a tuple $\mathcal{I} = (Q, \mathcal{M}_{sum}, \mathcal{V}, \mathcal{P}_c)$, where $Q$ is the natural language query, $\mathcal{M}_{sum}$ is the summary exposed by the Spatial Mirror, and $\mathcal{V}$ denotes optional 2D visual observations.

\textbf{Spatial Cognitive Primitives}
To operationalize the above paradigm, we introduce Spatial Cognitive Primitives as abstract interfaces to the Spatial Mirror, as shown in Figure~\ref{fig:pipeline}(\textit{d}). By bridging the gap between raw physical data and reasoning, these primitives enable the model to perform reasoning through simple logical composition. Their taxonomy is categorized as follows:

\textit{Perspective Primitives} For instance, as illustrated in Fig.~\ref{fig:pipeline}, when asked ``If you are standing at the door facing the sofa, is the water fountain on your left?'', VLMs frequently default to the egocentric 2D image pixel coordinates, struggling with allocentric reasoning. Humans resolve this by mentally placing themselves into that specific location \cite{burgess2006spatial}. To facilitate this, we design the perspective-taking primitive $set\_egocentric\_view(\texttt{pos},\texttt{view})$ and the perspective rotation primitive $turn(\texttt{left})$. When the agent invokes these primitives, $\mathcal{M}$ applies a coordinate frame transformation and all subsequent environment queries are inherently aligned to this new egocentric perspective. The agent thus never manipulates Euler angles or rotation matrices directly.

\textit{Planar Primitives} When planning paths or comprehending room layouts, humans naturally align with the gravity axis and construct 2D ``cognitive maps'' in their minds \cite{yang20252025ieeecv}. Inspired by this, we introduce the bird's-eye view projection $look\_top\_down(\mathcal{M}) \rightarrow \mathcal{M}_{2D}$ to reduce the reasoning complexity for tasks involving 2D planar layout relationships. Furthermore, the entity semantic direction query $relative\_direction(e)$ discretizes continuous coordinates into standardized textual directional primitives (e.g., \texttt{left\_front}) that align with human understanding.

\textit{Metric Primitives} 2D images inherently suffer from perspective illusions, leading VLMs to hallucinate absurd conclusions like ``Object A is very close to Object B'' merely due to pixel proximity. Introducing geometric metrics effectively mitigates this issue, and precise metric reasoning can be broadly applied across various spatial reasoning tasks. We introduce absolute geometric metric constraints based on the Spatial Mirror. Specifically, the entity property query $get\_entity(e_i)$ extracts rich geometric attributes, while $distance(e_i, e_j)$ and $query\_depth(\texttt{pixel\_xy})$ compute diverse 3D absolute distances between entities and pixel depth values, respectively.

\textbf{Programmatic Reasoning and Code Execution}
Building upon these spatial cognitive primitives, the agent adopts a pipeline that strictly decouples logical reasoning from computational execution. During the reasoning phase, the agent $\pi_\theta$ orchestrates the logic with cognitive primitives and synthesizes pseudocode snippets $P = \pi_\theta(\mathcal{I})$ that contain only primitive calls and control flow. During the computation phase, the system introduces an independent \textbf{Code Agent} to assert full control over the environment. It inherits the comprehensive code implementations of the primitive library $\mathcal{P}_{code}$ and handles all tedious engineering operations---ranging from parsing and filtering data structures, and managing variable/function scopes, to executing file I/O---ultimately assembling the pseudocode $P$ into an executable Python script and executing it against $\mathcal{M}$. This decoupled reasoning and deterministic computation mechanism yields a highly interpretable and strictly verifiable 3D reasoning framework.

\subsection{Motion-Aware Spatially Uniform Sampling}

Humans frequently exhibit non-uniform movement patterns during indoor exploration. Consequently, conventional time-uniform sampling is prone to capturing redundant frames during static intervals while missing critical viewpoints during rapid maneuvers, such as U-turns. To maximize geometric coverage within a fixed budget of $N$ frames, we propose a spatially uniform sampling strategy that dynamically adapts to the camera’s physical motion trajectory.

Given a raw video, we first perform high-framerate sampling and discard motion-blurred frames, yielding a candidate sequence of $T$ frames. Subsequently, we utilize a pre-trained 3D reconstruction model (e.g., Pi3X \cite{wang2026pi3permutationequivariantvisualgeometry}) to estimate the camera pose trajectory $\mathcal{P} = \{P_i\}_{i=1}^T$, where $P_i \in SE(3)$ is composed of a rotation matrix $R_i \in SO(3)$ and a translation vector $t_i \in \mathbb{R}^3$. We design a hybrid distance metric to characterize the spatial motion differences between adjacent frames. First, the translation variation is defined as $d_t(i) = \|t_{i+1} - t_i\|_2$. Second, since camera rotation around its own optical axis (roll) typically fails to provide effective novel perspectives, we solely extract the camera's forward viewing vector $f_i = R_i[:, 3]$. We then define the viewpoint variation as the angle between their viewing directions: $d_r(i) = \arccos (f_i^\top f_{i+1})$. To counteract scale ambiguity across diverse scenes, we perform global mean normalization to obtain $\tilde{d}_t(i)$ and $\tilde{d}_r(i)$, respectively. Finally, the hybrid motion distance between adjacent frames is defined as: $ d(i) = \tilde{d}_t(i) + \lambda \tilde{d}_r(i) $, where the hyperparameter $\lambda$ balances the relative contributions of translation and rotation in the motion metric.

We then map the entire camera sequence onto a 1D cumulative trajectory. The cumulative position of frame $k$ is $s_k = \sum_{i=1}^{k-1} d(i)$ for $k=1,\ldots,T$, with $s_1=0$. To extract $N$ keyframes, we uniformly divide the total trajectory length $s_T$ into equally spaced target sampling points $\hat{s}_k = k \cdot (s_T/N)$ for $k=1,\ldots,N$. We find the closest frame by binary search: $i_k = \arg\min_{1\le i\le T} |s_i - \hat{s}_k|$. Consequently, this approach fundamentally increases the sampling density in regions characterized by drastic camera movements, while sparsifying sampling in redundant areas of static or slow movement.

\section{Experiments}
\label{sec:experiments}

\begin{table*}[t]
\centering
\begingroup
\small
\resizebox{\linewidth}{!}{%
\begin{tabular}{lccccccccccccccc}
\toprule
 & \multicolumn{2}{c}{VSI-Bench} & \multicolumn{3}{c}{MindCube-tiny} & \multicolumn{2}{c}{MMSI-Bench} & \multicolumn{2}{c}{BLINK} & \multicolumn{3}{c}{3DSRBench} & \multicolumn{2}{c}{RoboSpatial} & \multicolumn{1}{c}{CV-Bench} \\
\cmidrule(lr){2-3} \cmidrule(lr){4-6} \cmidrule(lr){7-8} \cmidrule(lr){9-10} \cmidrule(lr){11-13} \cmidrule(lr){14-15} \cmidrule(lr){16-16}
Model & Num. & Mult. & Rot. & Amg. & Ard. & Pos. & Mot. & M.V. & Rel.D. & Loc. & Ori. & Mul. & Conf. & Comp. & 3D \\
\midrule
\multicolumn{16}{l}{\textit{Open-source}} \\
InternVL3-78B \cite{zhu2025arxivprepra} & 52.5 & 47.1 & 38.5 & 50.5 & 57.4 & 27.8 & 30.0 & 54.9 & 81.5 & \underline{77.8} & 56.0 & 57.7 & - & - & 88.6 \\
Qwen3-VL-235B \cite{bai2025qwen3vltechnicalreport} & 56.3 & \underline{66.4} & \underline{87.0} & 35.0 & 47.3 & 33.7 & 23.3 & 38.4 & 83.1 & 69.3 & 51.2 & \underline{63.0} & 76.4 & 66.6 & 92.6 \\
Qwen2.5-VL-32B \cite{bai2025arxivprepr} & 29.1 & 33.3 & 40.0 & 42.5 & 44.4 & 27.8 & 27.3 & 44.4 & 75.0 & 65.4 & 48.4 & 56.8 & 81.3 & 49.5 & 86.2 \\
LLaVA-OneVision-72B \cite{00802025transmachl} & 41.7 & 41.2 & - & - & - & 35.8 & 23.3 & 53.4 & 78.2 & 69.9 & 51.0 & 53.7 & - & - & 80.8 \\
\midrule
\multicolumn{16}{l}{\textit{Proprietary}} \\
GPT-4o \cite{openai2024arxivprepr} & 51.8 & 45.6 & 32.6 & 40.2 & 29.2 & 28.0 & 36.0 & 59.4 & 74.2 & 62.3 & 23.0 & 40.1 & 77.2 & 61.9 & 84.9 \\
GPT-5 \cite{openai2025gpt5} & 53.9 & 58.1 & \textbf{89.5} & 59.2 & 31.6 & 42.1 & 34.6 & 38.4 & 85.5 & 73.6 & 47.4 & 54.1 & 82.1 & 58.1 & 91.1 \\
Gemini-2.5-Pro \cite{comanici2025gemini25pushingfrontier} & 52.4 & 55.5 & 84.0 & 39.7 & 56.8 & 39.0 & 33.3 & 35.3 & 87.9 & 65.8 & 41.9 & 43.7 & 77.2 & \underline{68.6} & 92.5 \\
Qwen3.5-plus \cite{qwen2026qwen35} & \underline{57.1} & 66.1 & 76.5 & 40.0 & 60.4 & 35.1 & 37.3 & 24.1 & 87.9 & 73.6 & \underline{72.5} & 50.5 & \underline{84.5} & 63.8 & 93.2 \\
\midrule
\multicolumn{16}{l}{\textit{3D-Specific}} \\
SpatialBot-Phi2-3B \cite{cai20252025ieeein} & 18.5 & 31.3 & - & - & - & - & - & 44.4 & 66.1 & 60.8 & 44.9 & 47.5 & 72.4 & 22.9 & 69.1 \\
SpatialLLM \cite{ma20252025ieeecva} & - & - & 34.0 & 33.0 & 26.8 & 24.5 & 22.7 & - & - & 61.6 & 30.0 & 36.7 & - & - & 78.6 \\
SpaceR-7B \cite{ouyang2025arxivprepr} & 40.7 & 45.8 & 29.8 & 26.8 & 30.0 & 29.1 & 21.9 & - & - & - & - & - & - & - & 77.4 \\
SpaceLLaVA-13B \cite{chen20242024ieeecva} & 26.3 & 28.1 & 38.0 & 33.7 & 26.3 & - & - & 43.6 & 62.9 & 48.7 & 41.2 & 43.3 & 61.0 & 38.1 & 68.5 \\
Spatial-MLLM-4B \cite{wu2025arxivpreprb} & 52.7 & 43.8 & 33.8 & 28.3 & 34.5 & 28.5 & 18.0 & - & - & - & - & - & - & - & 63.3 \\
\midrule
\multicolumn{16}{l}{\textit{Spatial Agent}} \\
TIGeR \cite{han2025arxivprepr} & - & - & 33.0 & 26.7 & 28.3 & 29.1 & 26.0 & 60.1 & \textbf{91.9} & - & - & - & 82.1 & \textbf{82.9} & \textbf{95.7} \\
GCA \cite{chen2025arxivprepra} & - & - & 82.0 & \underline{59.8} & \underline{61.8} & \underline{52.8} & \underline{44.7} & \underline{85.7} & 71.0 & 77.1 & 57.4 & 61.7 & 82.9 & 61.0 & 90.8 \\
\textbf{CogSpace(Ours)} & \textbf{64.7} & \textbf{72.9} & 64.4 & \textbf{77.9} & \textbf{81.8} & \textbf{55.4} & \textbf{46.7} & \textbf{98.5} & \underline{88.7} & \textbf{79.6} & \textbf{84.4} & \textbf{65.3} & \textbf{86.2} & 67.6 & \underline{95.3} \\
\bottomrule
\end{tabular}%
}
\endgroup
\caption{Main experimental results across sub-categories of 3D spatial reasoning benchmarks. The best and second-best results are highlighted in \textbf{bold} and \underline{underlined}, respectively.}
\label{tab:main_results}
\end{table*}

\subsection{Experimental Setup}

\textbf{Implementation Details}
All evaluations are conducted under zero-shot and training-free settings. Regarding the instantiation of system modules, we employ the Qwen3.5 series \cite{qwen2026qwen35} as our foundation models by default. For the 3D visual expert library, we utilize Pi3X  \cite{wang2026pi3permutationequivariantvisualgeometry} for 3D reconstruction; Segment Anything Model 3 \cite{carion2025arxivprepr} is used for instance segmentation; orientation and depth estimation rely on Orient Anything V2 \cite{wang2026arxivprepr} and Depth Anything V3 \cite{lin2025arxivprepr}, respectively. All visual experts are deployed on a single NVIDIA A800 GPU, while the MLLMs are invoked via APIs.

\textbf{Benchmarks} We utilize seven representative spatial reasoning benchmarks across diverse task types and capability dimensions, including VSI-Bench \cite{yang20252025ieeecv}, MindCube-tiny \cite{yin2025arxivprepr}, MMSI-Bench \cite{yang2025mmsi}, 3DSRBench \cite{ma20252025ieeecv}, BLINK \cite{fu2024eccv}, RoboSpatial \cite{song20252025ieeecv} and CVBench \cite{akula2024advancesin}.

\textbf{Baselines}
We categorize the comparison baselines into three groups: \textbf{General VLMs}, encompassing state-of-the-art open-source and proprietary models in academia and industry; \textbf{3D-Specific VLMs}, referring to models post-trained on massive 3D spatial scene data, representing the current capability baseline of dedicated spatial intelligence; and \textbf{Spatial Agents}, containing agentic methods that utilize external tools and perform multi-stage reasoning for 3D tasks.

\subsection{Main Results}

Our framework consistently achieves SOTA or highly competitive performance across multiple 3D spatial reasoning benchmarks (Table~\ref{tab:main_results}). It significantly outperforms general VLMs, domain-specific 3D VLMs trained on massive 3D data \cite{chen20242024ieeecva}, and recent spatial agents \cite{zhang2026arxivprepr,han2025arxivprepr}. Notably, our performance gains are most pronounced in tasks demanding high-level mental imagination and counterfactual reasoning (e.g., MindCube \cite{yin2025arxivprepr}, 3DSRBench \cite{ma20252025ieeecv}, MMSI-Bench \cite{yang2025mmsi}), proving our framework's effectiveness for complex spatial reasoning.

In Table~\ref{tab:agent_comparison}, we further benchmark against related Visual Programming Agents on MindCube-tiny \cite{luo2026arxivprepr}. Results expose the limitations of existing paradigms: VADAR \cite{marsili20252025ieeecv} relies on LLMs for online tool generation, lacking robustness in complex nested reasoning; pySpatial \cite{luo2026arxivprepr} relies on 2D renderings of point clouds, which is computationally inefficient and lacks precise quantitative constraints. Meanwhile, GCA \cite{chen2025arxivprepra} monolithically intertwines visual tool orchestration, task reasoning, and 3D calculation within a single inference context, inevitably causing logical degradation in complex scenarios. Conversely, our architecture explicitly decouples reasoning from computation, grounding programmatic reasoning in precise metric geometry.

\begin{table}[t]
\centering
\begingroup
\small
\resizebox{\linewidth}{!}{%
\begin{tabular}{lcccc}
\toprule
Method & Rotation & Among & Around & Overall \\
\midrule
$^{\dagger}$pySpatial \cite{luo2026arxivprepr} & 41.8 & 64.9 & 72.7 & 62.4 \\
$^{\dagger}$VADAR \cite{marsili20252025ieeecv} & 33.5 & 40.7 & 46.8 & 40.8 \\
$^{\dagger}$ViperGPT \cite{surs20232023ieeecv} & 20.5 & 41.0 & 40.4 & 37.0 \\
$^{\ddagger}$GCA \cite{chen2025arxivprepra} & \textbf{82.0} & 59.8 & 61.8 & 64.2 \\
$^{\ast}$GCA (matched) & \underline{79.5} & 62.3 & 72.8 & 68.1 \\
\midrule
$^{\dagger}$\textbf{CogSpace(Ours)} & 45.5 & \underline{76.0} & \underline{78.4} & \underline{70.8} \\
$^{\ast}$\textbf{CogSpace(Ours)} & 64.4$\pm$0.4 & \textbf{77.9$\pm$0.6} & \textbf{81.8$\pm$0.5} & \textbf{76.2$\pm$0.4} \\
\bottomrule
\end{tabular}%
}
\endgroup
\caption{Spatial programming agents on MindCube-tiny. GCA (matched) uses the same visual experts and VLM as CogSpace. The best and second-best scores are \textbf{bold} and \underline{underlined}, respectively. VLM backbones are $^{\dagger}$ GPT-4o, $^{\ddagger}$ Qwen3-VL-Thinking, and $^{\ast}$ Qwen3.5-plus.}
\label{tab:agent_comparison}
\end{table}

\subsection{Error Propagation Analysis}

Error tracing is critical for understanding performance bottlenecks in complex agent systems. Given our system's interpretability, we quantitatively break down errors across perception, reasoning, and computation stages. To isolate the impact of errors in Spatial Mirror, we evaluated our framework using an ideal oracle constructed directly from GT metadata on VSI-Bench \cite{yang20252025ieeecv} and MindCube-tiny \cite{yin2025arxivprepr}. As shown in Table~\ref{tab:error_propagation}, GT mirror source with our reasoning scaffold achieves near-perfect reasoning capabilities, with all metrics exceeding 90\%. This remarkable performance confirms that our structural decoupling successfully unleashes the spatial intelligence of MLLMs, ensuring that they are correctly and effectively utilized for complex 3D spatial reasoning.

\begin{table}[t]
\centering
{\small
\setlength{\tabcolsep}{1pt}
\begin{tabular*}{\linewidth}{@{}l@{\extracolsep{\fill}}ccccccc@{}}
\toprule
& \multicolumn{4}{c}{VSI-Bench} & \multicolumn{3}{c}{MindCube-tiny} \\
\cmidrule(lr){2-5} \cmidrule(l){6-8}
Source & \shortstack{Obj.\\cnt.} & \shortstack{Abs.\\dist.} & \shortstack{Rel.\\dist.} & \shortstack{Rel.\\dir.} & Rot. & Amg. & Ard. \\
\midrule
GT & 100 & 100 & 94.4 & 93.6 & 93.5 & 95.7 & 90.8 \\
Visual experts & 68.5 & 72.7 & 65.9 & 78.6 & 64.4 & 77.9 & 81.8 \\
\bottomrule
\end{tabular*}\par}
\caption{Performance with Ground Truth (GT) vs. Spatial Mirror constructed via multi-expert visual pipeline.}
\label{tab:error_propagation}
\end{table}

To further quantify errors, we performed Error Component Attribution on failure cases (Table~\ref{tab:error_attribution}). On VSI-Bench, suboptimal Spatial Mirror construction (due to visual model errors) accounts for 88.1\% of total failures. Logical planning defects during reasoning account for 9.2\%, while computation stage crashes represent only 2.7\%. On MindCube-tiny, the attribution is 74.0\%, 24.7\%, and 1.3\%, respectively. Despite these limitations, our method still outperforms end-to-end approaches and other agentic paradigms.

\begin{table}[t]
\centering
{\small
\begin{tabular*}{\linewidth}{@{}l@{\extracolsep{\fill}}cc@{}}
\toprule
Stage & VSI-Bench & MindCube-tiny \\
\midrule
Perception & 88.1\% & 74.0\% \\
Reasoning & 9.2\% & 24.7\% \\
Computation & 2.7\% & 1.3\% \\
\bottomrule
\end{tabular*}\par}
\caption{Share of failures attributed to each pipeline stage.}
\label{tab:error_attribution}
\end{table}

\subsection{Ablation Studies}

\begin{table}[t]
\centering
\begingroup
\small
\setlength{\tabcolsep}{1mm}
\begin{tabular}{@{}clccc@{}}
\toprule
Variant & Reasoning Paradigm & Refine & MindCube & VSI-tiny \\
\midrule
\multicolumn{5}{@{}l}{\textit{No Mirror}} \\
(A) & Text CoT & -- & 51.8 & 58.3 \\
\midrule
\multicolumn{5}{@{}l}{\textit{Oracle (GT Mirror)}} \\
(B) & Text CoT & -- & 71.6 & 79.0 \\
(C) & Basic Code & -- & 81.8 & 76.7 \\
(D) & 3D Geometric APIs & -- & 82.9 & 80.5 \\
(E) & $\mathcal{P}_c$ Orchestration & -- & \textbf{94.1} & \textbf{84.7} \\
\midrule
\multicolumn{5}{@{}l}{\textit{Visual Experts Mirror}} \\
(F) & $\mathcal{P}_c$ Orchestration & $\times$ & 67.3 & 62.1 \\
(G) & $\mathcal{P}_c$ Orchestration & $\checkmark$ & \textbf{76.2} & \textbf{68.7} \\
\bottomrule
\end{tabular}
\endgroup
\caption{Core ablation on MindCube-tiny (accuracy) and the official VSI-Bench-tiny split (aggregate score), in percent.}
\label{tab:core_components}
\end{table}

\textbf{Ablation on Core Components}
To quantify specific designs, in Table~\ref{tab:core_components}, we conducted a progressive ablation study along two dimensions: \textbf{Mirror Source} (Ground Truth (GT) vs. Visual-Experts-built) and \textbf{Reasoning Paradigm} (pure-text Chain-of-Thought (CoT), basic code generation, 3D Geometric API augmented code generation, and our proposed cognitive primitive orchestration). Variants B--E operate free from visual perception errors using a GT mirror, whereas Variants F--G operate in realistic environments constructing the mirror via the multi-expert visual pipeline.

Compared to direct prediction without a mirror (Variant A, 51.81\%), introducing the Spatial Mirror with text CoT (Variant B, 71.62\%) brings gains but insufficient. Switching to basic code generation (Variant C, 81.81\%), where the model freely writes Python code using only generic libraries, further avoids numerical hallucination. Critically, Variant D equips the model with the same low-level 3D geometric processing functions but exposes them as raw APIs that the model must invoke and compose manually, yielding only 82.94\%. In contrast, our full $\mathcal{P}_c$ orchestration (Variant E) abstracts these identical operations into high-level cognitive primitives, reaching a saturated 94.10\% under oracle settings. Since Variants D and E share identical underlying geometric capabilities and differ only in the abstraction level of the interface, this gap demonstrates that the performance gain stems from the cognitive primitive abstraction itself. Furthermore, confronting ``in-the-wild'' system-built mirrors (Variant F) degrades performance to 67.33\%, while interactive feedback (Variant G) recovers it to 76.24\%, ensuring robust zero-shot deployment in noisy environments.

\textbf{Cross-Model Generalization}
To validate our agent architecture as a universal enhancement framework, we evaluated diverse VLMs under direct CoT versus integration as our backend (CogSpace). As demonstrated in Table~\ref{tab:cross_model}, while VLMs showcase varying limitations during native end-to-end CoT prediction, plugging into our framework reaps remarkable performance enhancements (with absolute gains of 21.81--31.90 percentage points), and their ultimate performances converge tightly around 70\%-77\%. This verifies our approach acts as a generic spatial intelligence liberation mechanism. By emancipating VLMs from visual perception and 3D computation to perform high-level cognitive planning, we successfully awake zero-shot 3D spatial reasoning capabilities with their spatial common sense.

\begin{table}[t]
\centering
\begingroup
\small
\setlength{\tabcolsep}{1mm}
\begin{tabular}{lcc}
\toprule
VLM Backend & CoT & CogSpace(Ours) \\
\midrule
Kimi-K2.5 \cite{team2026arxivprepr}  & 52.48\% & \textbf{74.29\%} (+21.81) \\
Qwen3.5-Plus \cite{qwen2026qwen35}  & 51.81\% & \textbf{76.24\%} (+24.43) \\
GPT-4o \cite{openai2024arxivprepr} & 38.86\% & \textbf{70.76\%} (+31.90) \\
\bottomrule
\end{tabular}
\endgroup
\caption{Ablation study on generalizability across different VLMs on MindCube-tiny.}
\label{tab:cross_model}
\end{table}

\begin{table}[t]
\centering
\begingroup
\small
\setlength{\tabcolsep}{3pt}
\resizebox{\linewidth}{!}{%
\begin{tabular}{lcccc}
\toprule
 & \multicolumn{2}{c}{VSI-Bench-tiny (Score \%)} & \multicolumn{2}{c}{SQA3D-subset (EM-1)} \\
\cmidrule(lr){2-3} \cmidrule(lr){4-5}
Model & Time-Unif. & Spat.-Unif. & Time-Unif. & Spat.-Unif. \\
\midrule
Qwen3-Plus   & 65.13 & 67.07 (+1.94) & 58.55 & 58.26 (-0.29) \\
Kimi-K2.5    & 50.63 & 52.96 (+2.33) & 58.55 & 58.84 (+0.29) \\
Qwen3-VL-8B  & 58.01 & 59.08 (+1.07) & 50.14 & 55.65 (+5.51) \\
Qwen3.5-27B  & 63.93 & 66.56 (+2.63) & 61.74 & 62.90 (+1.16) \\
\bottomrule
\end{tabular}%
}
\endgroup
\caption{Ablation on keyframe sampling strategies across various MLLMs on two video-based benchmarks.}
\label{tab:sampling_ablation}
\end{table}

\textbf{Validation of Spatially Uniform Sampling}
We compared our spatially uniform sampling against baseline time-uniform sampling on VSI-Bench-tiny \cite{yang20252025ieeecv} and a separate natural-text VQA dataset, SQA3D-subset \cite{ma2022sqa3d}. We used a context window of 64 frames (with $\lambda=5$). Table~\ref{tab:sampling_ablation} details how the motion-aware schema robustly boosts performance across MLLMs of assorted capabilities and parameter scales.

\section{Conclusion}

In this paper, we present CogSpace, a decoupled cognitive agent framework designed to unleash the spatial intelligence in MLLMs under a zero-shot and training-free paradigm. By structurally decoupling perception, reasoning, and computation, our approach establishes a spatial reasoning pathway grounded on a precise metric-level geometric foundation, which more closely aligns with human cognitive logic. Additionally, we introduce a motion-aware spatially uniform keyframe sampling strategy to construct a more informative multi-view observation set under constrained input budgets. Extensive experiments demonstrate that our framework achieves state-of-the-art or highly competitive performance across diverse spatial intelligence benchmarks, while consistently showing robust generalization gains with different foundation backends.

\section*{Acknowledgments}
This work was supported in part by the Mobile Information Networks National Science and Technology Major Project (No.~2026ZD1305800) and the Key R\&D Program of Zhejiang Province (No.~2025C01075, 2026C01016).

{\small
\bibliography{references}
}

\appendix
\setcounter{secnumdepth}{1}

\section*{Technical Appendices and Supplementary Material}

\noindent\textbf{Contents of Appendices}
\begin{itemize}
    \item Appendix~\ref{sec:appendix_sampling}: Details of Motion-Aware Spatially Uniform Keyframe Sampling Strategy
    \item Appendix~\ref{sec:appendix_extra_exp}: Additional Evaluations and Ablations
    \item Appendix~\ref{sec:appendix_benchmark}: Benchmark Details and Additional Analysis
    \item Appendix~\ref{sec:appendix_case_studies}: Additional Qualitative Case Studies
    \item Appendix~\ref{sec:appendix_prompts}: Prompt Templates for the Agents
    \item Appendix~\ref{sec:appendix_limitations}: Limitations
\end{itemize}

\section{Details of Motion-Aware Spatially Uniform Keyframe Sampling Strategy}
\label{sec:appendix_sampling}

\subsection{Motivation and Algorithm Details}

In tasks centered on 3D spatial understanding and reasoning, time-uniform sampling exhibits clear limitations: the temporal continuity of video frames does not equate to uniform camera motion in 3D space. An ideal keyframe set should maximize the spatial viewpoint coverage of the scene within a limited budget of $N$ frames. To this end, we propose a spatially uniform sampling strategy driven by the actual camera motion trajectory, coupled with a lightweight motion blur pre-filtering mechanism, thereby establishing a higher-quality multi-view observation set of the 3D space.

The overall problem is modeled as follows: given a raw video captured by a moving camera, to balance computational efficiency and the relative completeness of spatial information, we first execute an initial time-uniform sampling at a relatively high fixed frame rate (e.g., $3\text{ FPS}$) to eliminate absolute temporal redundancy. Subsequently, the downsampled image set can be denoted as a chronologically ordered sequence $\mathcal{I} = \{I_1, I_2, ..., I_T\}$, where $I_i \in \mathbb{R}^{H \times W \times 3}$ represents the $i$-th image frame. Building upon this, we employ a 3D visual foundation model (e.g., Pi3X \cite{wang2026pi3permutationequivariantvisualgeometry}) to perform 3D reconstruction, thereby estimating the corresponding camera pose sequence $\mathcal{P} = \{P_1, P_2, ..., P_T\}$ for all $T$ frames. Here, $P_i \in SE(3)$ denotes the rigid body transformation from the camera coordinate system to the world coordinate system, typically described by a $4 \times 4$ extrinsic matrix:
\begin{equation}
P_i =
\begin{bmatrix}
R_i & t_i \\
0 & 1
\end{bmatrix}
\end{equation}
where $R_i \in SO(3)$ is the rotation matrix indicating the camera orientation, and $t_i \in \mathbb{R}^3$ is the translation vector of the camera in the world coordinate system. Our goal is to select a keyframe index set $\mathcal{S} \subset \{1, 2, ..., T\}$ of a fixed size $N$ (i.e., $|\mathcal{S}| = N$) from the original sequence of length $T$. This set must maximize the effective viewpoint coverage of the camera in 3D space under a fixed budget. Specifically, our algorithm is divided into three stages:

\paragraph{1. Motion Blur Pre-filtering}
Videos captured by handheld devices or mobile robots are prone to directional motion blur during rapid movement, which degrades image usability and introduces errors in downstream tasks. Before sampling, we introduce a lightweight evaluation module to filter out blurry frames. Specifically, we combine two complementary metrics:
\begin{itemize}
    \item \textbf{Laplacian Variance:} Measures the intensity of high-frequency edges in the image. It is defined as $L(I) = \mathrm{Var}(\nabla^2 I)$. When $L(I)$ falls below a threshold, it indicates severe high-frequency attenuation and overall uniform smoothing in the image.
    \item \textbf{Gradient Anisotropy:} Motion blur exhibits significant directionality. We calculate the gradient variances in the horizontal and vertical directions, $\sigma_x^2$ and $\sigma_y^2$, respectively, and define the anisotropy metric as $A(I) = \frac{\max(\sigma_x^2, \sigma_y^2)}{\min(\sigma_x^2, \sigma_y^2)}$. If $A(I)$ is significantly greater than 1, it indicates strong directional motion blur in the image.
\end{itemize}
The filtering rule is $L(I) \leq \tau_{blur}$ and $A(I) \geq \tau_{ani}$. This joint rule effectively avoids mistakenly discarding frames with mild uniform blur merely caused by exposure or slight defocusing, while accurately identifying frames that have lost usability due to intense motion.

\paragraph{2. Camera Motion Measurement}
We need to characterize the differences in position and viewpoint between adjacent frames in 3D space. To prevent the useless degree of freedom of rotation around the camera's optical axis (roll) from interfering with the measurement, we extract the camera's \textbf{forward viewing direction} $f_i = R_i[:,3]$ (where $f_i \in \mathbb{R}^3, \|f_i\|_2 = 1$). The observation viewpoint change between two adjacent frames is defined as the angle between their viewing directions:
\begin{equation}
d_r(i) = \arccos (f_i^\top f_{i+1})
\end{equation}
The translational change between adjacent frames is their Euclidean distance:
\begin{equation}
d_t(i) = \|t_{i+1} - t_i\|_2
\end{equation}

To enhance the robustness of the metric against scale uncertainty during the reconstruction process across different scenes, we perform global mean normalization on both the translation and rotation distances, yielding $\tilde{d}_t(i)$ and $\tilde{d}_r(i)$. Ultimately, the hybrid motion distance is defined as:
\begin{equation}
d(i) = \tilde{d}_t(i) + \lambda \tilde{d}_r(i)
\end{equation}
The weight hyperparameter $\lambda$ balances the contribution of translation and viewpoint transformation to the evolution of visual content.

\paragraph{3. Trajectory-length-based Uniform Sampling}
We map the entire camera pose sequence into a discrete 1D cumulative geometric trajectory. The cumulative trajectory length of the $k$-th frame on this trajectory is:
\begin{equation}
s_k = \sum_{i=1}^{k-1} d(i), \quad k=1,\ldots,T, \quad s_1=0.
\end{equation}
To select $N$ keyframes along this nondecreasing trajectory $\mathcal{S} = \{s_1,\ldots,s_T\}$, we divide the total length $s_T$ into $N$ intervals of length $\Delta = s_T/N$, giving target positions $\hat{s}_k = k\Delta$. Finally, we retrieve the actual frame indices in the original sequence that best match the target $\hat{s}_k$ using binary search:
\begin{equation}
i_k = \arg\min_{1\le i\le T} |s_i - \hat{s}_k|
\end{equation}
The time complexity of this search is only $\mathcal{O}(N \log T)$. This approach automatically increases the sampling density in regions with intense motion and large viewpoint changes, while effectively sparsifying the sampling in static redundant regions.

\subsection{Algorithm Pseudocode}
The logic of the entire motion-aware spatially uniform keyframe selection process is summarized in Algorithm~\ref{alg:sampling}.

\begin{algorithm}[!htb]
\caption{Motion-Aware Spatially Uniform Frame Sampling}
\label{alg:sampling}
\textbf{Input}: Raw video $V_{raw}$, Sampling rate $FPS=3$, Blur thresholds $\tau_{blur}, \tau_{ani}$, Translation-rotation trade-off weight $\lambda$, Target frame budget $N$ \\
\textbf{Output}: Sampled critical frames $\{I_{i_k}\}_{k=1}^N$
\begin{algorithmic}[1]
\STATE \textbf{//} \textit{Stage 0: Initial high frame-rate sampling ($3 \text{FPS}$)}
\STATE $V_{target} \leftarrow \text{UniformTimeSample}(V_{raw}, FPS)$
\STATE $\mathcal{I} \leftarrow \emptyset$
\STATE \textbf{//} \textit{Stage 1: Motion Blur Pre-filtering}
\FOR{each frame $I$ in $V_{target}$}
    \IF{$\text{Var}(\nabla^2 I) \geq \tau_{blur}$ \OR $\text{Anisotropy}(\nabla I) \leq \tau_{ani}$}
        \STATE $\mathcal{I}.\text{append}(I)$
    \ENDIF
\ENDFOR
\STATE $T \leftarrow |\mathcal{I}|$
\STATE \textbf{//} \textit{Stage 2: 3D Reconstruction \& Camera Pose Estimation}
\STATE $\mathcal{P} \leftarrow \text{CameraPoseEstimation}(\mathcal{I})$ \quad \textbf{//} $\mathcal{P} = \{P_1, \dots, P_T\}$
\STATE \textbf{//} \textit{Stage 3: Camera Motion Measurement}
\FOR{$i=1$ \TO $T$}
    \STATE $t_i, R_i \leftarrow P_i$
    \STATE $f_i \leftarrow R_i[:, 3]$
\ENDFOR
\FOR{$i=1$ \TO $T-1$}
    \STATE $d_t(i) \leftarrow \|t_{i+1} - t_i\|_2$, \quad $d_r(i) \leftarrow \arccos(f_i^\top f_{i+1})$
\ENDFOR
\STATE Normalize $d_t(i) \rightarrow \tilde{d}_t(i)$ and $d_r(i) \rightarrow \tilde{d}_r(i)$ by global mean
\STATE $s_1 \leftarrow 0$
\FOR{$i=1$ \TO $T-1$}
    \STATE $d(i) \leftarrow \tilde{d}_t(i) + \lambda \tilde{d}_r(i)$
    \STATE $s_{i+1} \leftarrow s_i + d(i)$
\ENDFOR
\STATE \textbf{//} \textit{Stage 4: Trajectory-length-based Uniform Sampling}
\STATE $S \leftarrow s_T$, \quad $\Delta \leftarrow S / N$
\STATE sampled\_indices $\leftarrow \emptyset$
\FOR{$k=1$ \TO $N$}
    \STATE $\hat{s}_k \leftarrow k \cdot \Delta$
    \STATE $i_k \leftarrow \arg\min_{1\le i\le T} |s_i - \hat{s}_k|$ \quad \textbf{//} \textit{Binary Search in $\mathcal{O}(\log T)$}
    \STATE sampled\_indices.\text{append}($i_k$)
\ENDFOR
\RETURN $\{ \mathcal{I}[i_k] \mid i_k \in \text{sampled\_indices} \}$
\end{algorithmic}
\end{algorithm}

\subsection{Qualitative Case Study}

To intuitively demonstrate the superiority of our proposed motion-aware sampling strategy over traditional time-uniform sampling, we conducted a qualitative comparative analysis on two extreme camera motion patterns from the actual dataset:

\begin{figure}[!t]
    \centering
    \includegraphics[width=\linewidth]{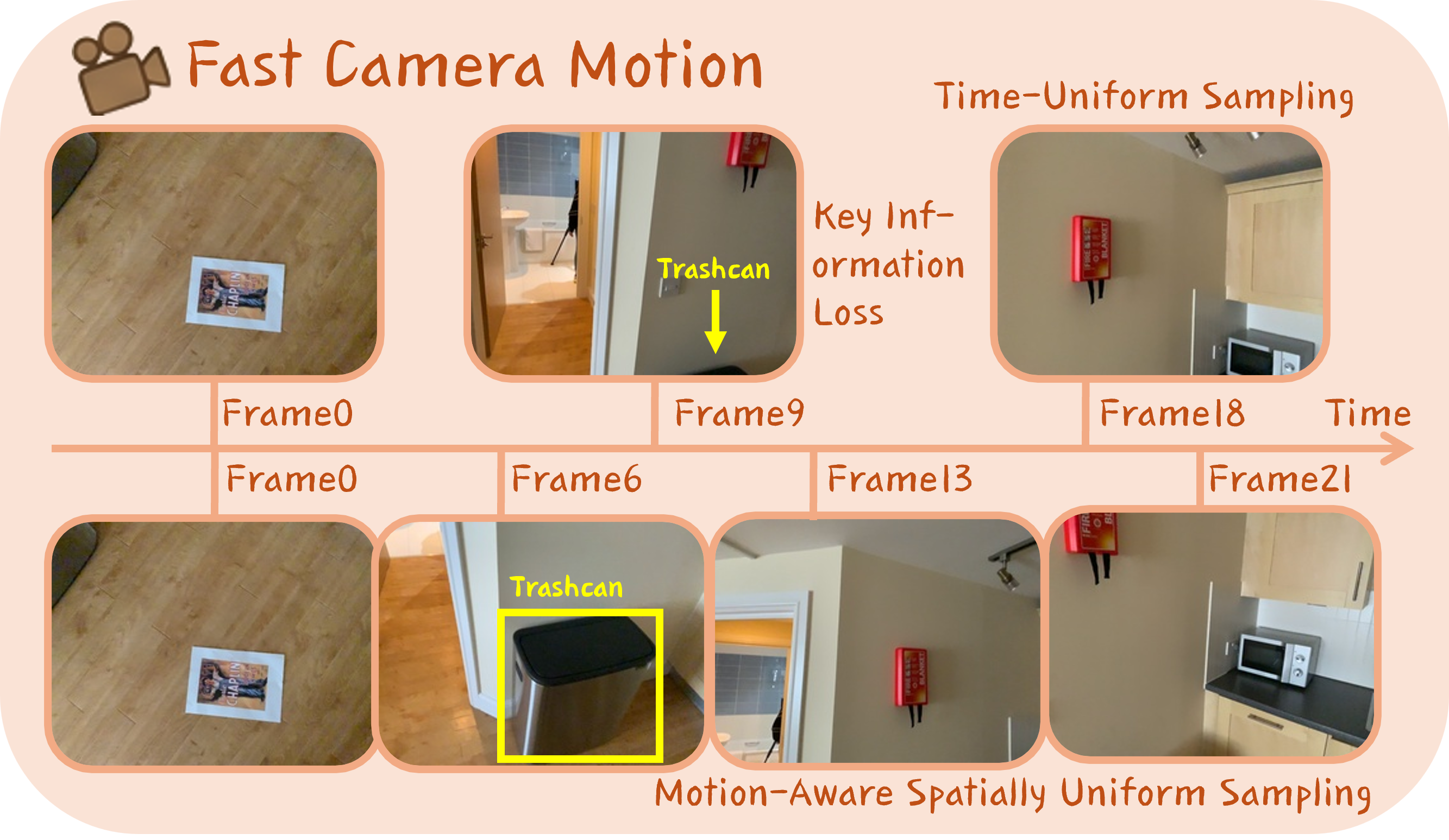}
    \caption{Spatially uniform sampling increases the sampling density under fast camera motion.}
    \label{fig:fast_motion}
\par\medskip
    \includegraphics[width=\linewidth]{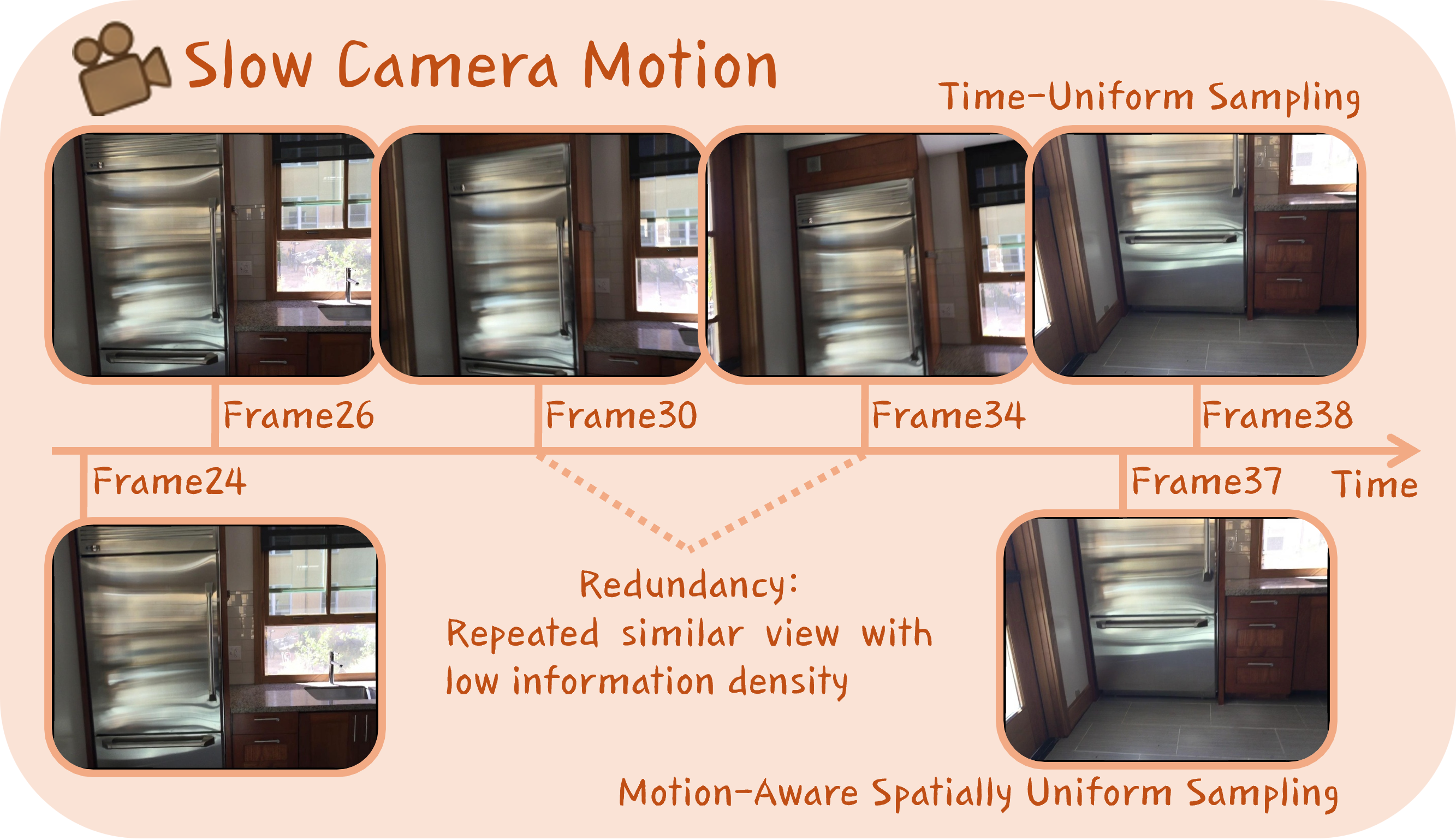}
    \caption{Spatially uniform sampling sparsifies the temporal sampling rate under slow camera motion.}
    \label{fig:slow_motion}
\end{figure}

\paragraph{Information Retention under Fast Camera Motion} During the scene exploration phase where the camera undergoes large-angle changes, the spatial layout within the field of view shifts rapidly. As shown in Figure~\ref{fig:fast_motion}, traditional time-uniform sampling, due to its fixed temporal intervals, easily skips over time windows containing key objects. This leads to crucial targets that briefly appear in the view, such as a ``Trashcan,'' being missed, resulting in irreversible ``Key Information Loss.'' In contrast, during this fast-motion phase, our motion-aware strategy, through uniform partitioning and mapping of the motion space, automatically increases the sampling density within this time window. It successfully captures important viewpoints, ensuring the completeness of the spatial information required for 3D reasoning.

\paragraph{Redundancy Elimination under Slow Camera Motion} In Figure~\ref{fig:slow_motion}, when the camera exhibits near-static slow-speed exploration, time-uniform sampling mechanically extracts a large number of highly homogeneous static images. Such visual redundancy with "Low Information Density" needlessly consumes the MLLM's precious computational attention resources and context window. However, in our strategy, because the 3D translation and rotation caused by the slow motion are minimal, the algorithm automatically sparsifies the temporal sampling rate for this phase, achieving an effective pruning of invalid information.

\subsection{Ablation on weight $\lambda$}

\begin{figure}[t]
\centering
\includegraphics[width=\linewidth]{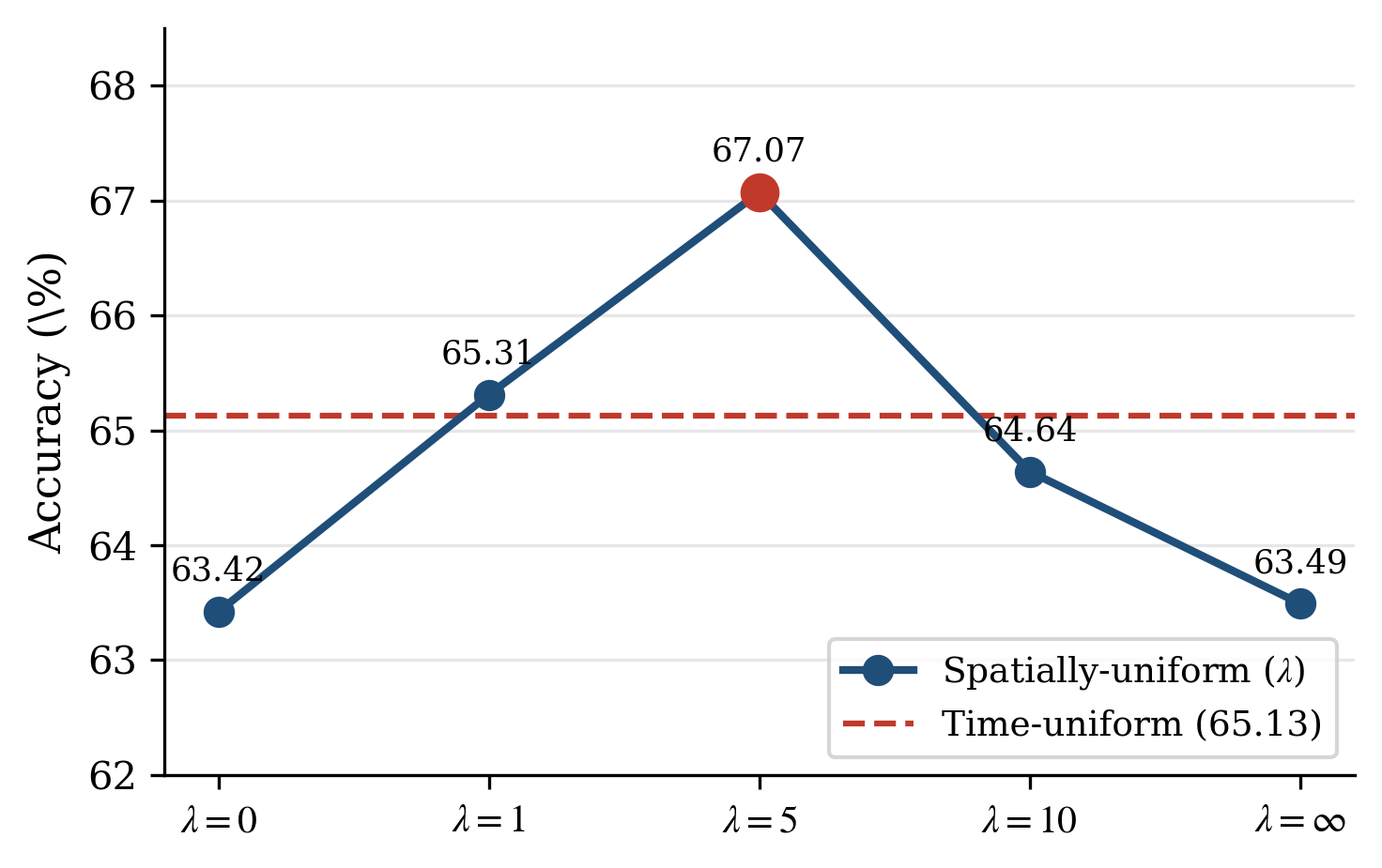}
\caption{Ablation on weight $\lambda$ on VSI-Bench-tiny. The dashed line denotes the time-uniform sampling baseline; the best result ($\lambda=5$) is highlighted.}
\label{fig:lambda_ablation}
\end{figure}

To quantify internal motion weight contributions, we ablated the rotation coefficient $\lambda$ on VSI-Bench-tiny utilizing Qwen3-Plus (Figure~\ref{fig:lambda_ablation}). Comparative results empirically demonstrate that blending translation and rotation cues ($\lambda=5$) captures a significantly more representative global visual context than heavily isolating either modality ($\lambda=0$ or $\lambda=\infty$).

\section{Additional Evaluations and Ablations}
\label{sec:appendix_extra_exp}

To further support the main method and sampling strategy proposed in the main paper, this section provides supplementary analyses and ablation studies. Specifically, we verify the reproducibility and stability of our framework across repeated runs, analyze its computational efficiency, and conduct a fine-grained attribution of perception-stage errors. We further present ablation studies on input modality configurations and dataset subsampling, and detail the implementation of 2D Hints with a case study.

\subsection{Computational Efficiency Analysis}
\label{subsec:appendix_efficiency}

Driven by the strict perception-reasoning decoupling of our framework, this section separately discusses the computational costs of the two sides---the perception side (multi-expert visual pipeline) and the reasoning side (VLM API calls)---to verify the practical deployability of the framework.

\paragraph{Cost of the Multi-Expert Visual Pipeline.}
We use the VSI-Bench video modality, which consumes the most resources in our experiments, as the worst-case reference: its raw input consists of videos with thousands of frames, sampled by the motion-aware spatially uniform keyframe sampling strategy. Under our experimental setup, the actual processing scales of the three visual experts (reconstruction, segmentation, and orientation estimation) are approximately 100--200 frames, about 64 frames, and a number of frames equal to the count of scene labels, respectively. The per-unit processing latency of each expert on a single NVIDIA A800 GPU is: reconstruction averaging 136.08 ms/frame, segmentation averaging 102.51 ms/(frame$\cdot$label), and orientation estimation averaging 100.83 ms/label. It can be seen that even under the most resource-intensive video modality, the end-to-end construction time of the entire Spatial Mirror can still be maintained at the second level, and this overhead can be further compressed with improvements in GPU performance and increases in the number of available GPUs. It should be emphasized that the above statistics are taken from the most unfavorable video scenario; for other datasets (which typically contain only a few multi-view images), the perception-side time cost will be significantly lower. Moreover, the finally constructed Spatial Mirror can be cached and reused across multiple runs, thereby both ensuring the consistency of Spatial Mirror construction and substantially reducing the computational overhead of repeated experiments.

\paragraph{Cost of VLM API Calls.}
Thanks to the above decoupling design, the VLM does not directly receive dense raw video frames during the reasoning stage---the Spatial Mirror has already compressed the visual signals into a structured lightweight representation. Therefore, even under the most resource-consuming video modality, a single VLM inference can also be maintained at the second level. Under the experimental setup (uniformly using the prompt templates provided in Appendix~\ref{sec:appendix_prompts}, randomly sampling 100 questions to cover the task distribution differences across datasets, and executing only the complete three-stage requests), the average inference time per sample is approximately 17.05 seconds, and the average token consumption is approximately 10704. It should be noted that, since this component relies on remote API calls, the actual measured values are significantly affected by the network environment, the service provider, and the category of the invoked model. More importantly, since the Spatial Mirror itself has already performed structured compression on the visual input, the expansion of the visual input budget does not directly translate into a proportional increase in the computational load of this part---this is also the key reason why our framework can maintain controllable reasoning even when facing high-density visual inputs.

Table~\ref{tab:appendix_gca_efficiency} compares CogSpace and GCA on MindCube-tiny under matched GPU resources.

\begin{table}[t]
\centering
\begingroup
\setlength{\tabcolsep}{1mm}
\begin{tabular}{@{}lrr@{}}
\toprule
Metric & CogSpace & GCA \\
\midrule
Mean API tokens/question & 9.8K (Max 17.5K) & 21.1K \\
P90 LLM-call turns & $\leq 5$ & $\leq 8$ \\
Mean visual-expert call turns & 1.53 & 1.62 \\
\bottomrule
\end{tabular}
\endgroup
\caption{MindCube-tiny efficiency under matched GPU resources. API token counts include visual tokens.}
\label{tab:appendix_gca_efficiency}
\end{table}

\begin{figure}[t]
  \centering
  \includegraphics[width=\linewidth]{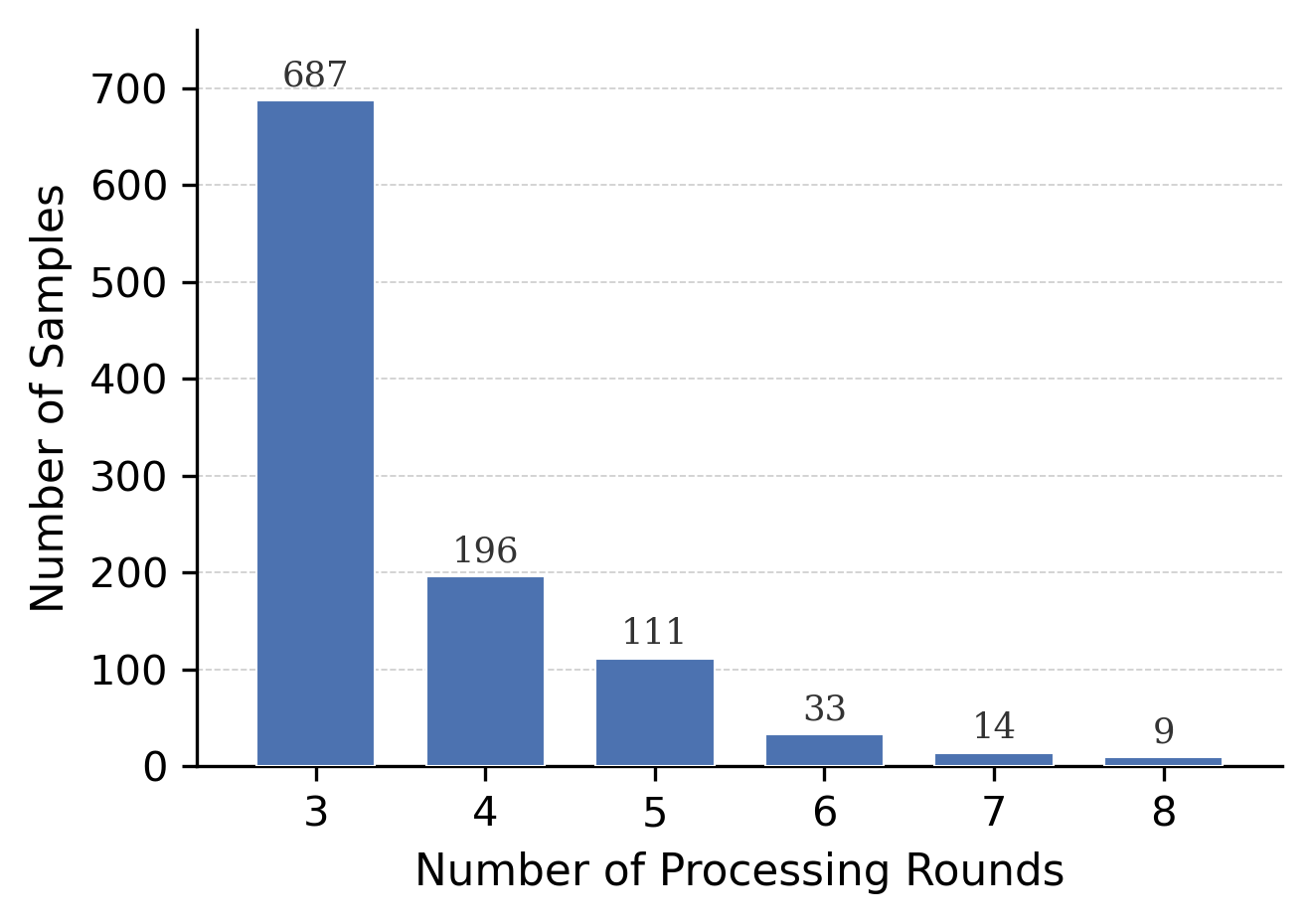}
  \caption{Distribution of agent rollout rounds on MindCube-tiny (1050 samples). Most samples converge within 3--5 rounds.}
  \label{fig:rollout_dist}
\end{figure}

\paragraph{Iterative Convergence: Distribution of Agent Rollout Rounds.}
Since our framework adopts an iterative agent loop, the number of rollout rounds required for a single sample directly determines the upper bound of the overall reasoning overhead. We report the statistics of this round-count distribution on MindCube-tiny (1050 samples in total), and the results are shown in Figure~\ref{fig:rollout_dist}. It can be observed that approximately 65.4\% of the samples can converge and complete reasoning within the minimum 3 rounds; cumulatively, the proportion of samples completed within 4 rounds rises to 84.1\%, and the proportion completed within 5 rounds further rises to 94.7\%, while samples requiring 6 rounds or more account for only about 5.3\%. This distribution indicates that, under the constraints of the structured Spatial Mirror and the limited cognitive primitives, the agent can converge stably and efficiently---the vast majority of tasks can reach an answer within a small number of rounds without repeated trial and error, thereby avoiding the additional API calls and token consumption brought by large-round iterations.

Table~\ref{tab:appendix_refinement_costs} summarizes refinement and code retries. The visual-expert turn count includes the initial Mirror construction. For the refinement count, each point-prompt or deduplication decision on a shared scene was attributed to the questions using that scene.

\begin{table}[t]
\centering
\begin{tabular}{@{}lrrr@{}}
\toprule
Event & Turns (\%) & Tokens (\%) \\
\midrule
Refinement & 14.8 & 1.1 \\
Code retry & 1.6 & 2.8 \\
\bottomrule
\end{tabular}
\caption{Refinement and code retries on MindCube-tiny. The share columns use recorded turns and API tokens, respectively.}
\label{tab:appendix_refinement_costs}
\end{table}

\subsection{Error Attribution and Perception Failure Analysis}
\label{subsec:appendix_perception_error}

\paragraph{Stage-Level Attribution.}
For each failed example in the main paper's error analysis (Table~\ref{tab:error_attribution}), we replace the visual-expert Spatial Mirror with a ground-truth (GT) Mirror and replay the recorded reasoning trajectory. If the substitution corrects the answer, the failure is assigned to perception. Among the remaining cases, we assign failures without a valid answer from code execution to computation and assign the rest to reasoning. Since errors may co-occur, we identify the first sufficient cause.

\paragraph{Manual Perception Failure Analysis.}
As stated in the main paper's error propagation analysis, on the MindCube dataset, errors introduced by the visual perception modules (segmentation, reconstruction, and orientation estimation) account for 74.0\% of all system errors, constituting the primary bottleneck of current performance. To more precisely locate the error sources within the perception stage, we conduct a finer-grained attribution analysis of perception defects here.

Since MindCube does not provide per-sample perception ground truth under this task configuration, we adopt the following screening strategy: from the three sub-tasks (Rotation, Among, Around), we select 20 error samples each caused by perception defects---i.e., failure cases that can be correctly resolved when using the oracle ground-truth Spatial Mirror---yielding 60 samples in total. We then manually analyze these 60 samples one by one, attributing each to only a single most dominant perception error source. The attribution results are shown in Table~\ref{tab:appendix_perception_error}.

\begin{table*}[ht]
\centering
\begin{tabular}{lcc}
\toprule
Error Source & Proportion & Typical Manifestation \\
\midrule
Segmentation & 46.7\% & False detection, large-area mask missing or overflow \\
Orientation Estimation & 35.0\% & Axis-symmetry confusion, orientation notably deviating from ground truth \\
3D Reconstruction & 18.3\% & Point cloud noise causing bounding-box size/position drift \\
\bottomrule
\end{tabular}
\caption{Fine-grained error attribution in the perception stage (MindCube, 60 perception-defective samples).}
\label{tab:appendix_perception_error}
\end{table*}

Furthermore, owing to differences across datasets, the error patterns and their distributions may vary---for instance, on the numerical tasks of VSI-Bench, metric-level reconstruction precision substantially affects performance. Nevertheless, these visual expert modules are pluggable in our architecture. They interface with the system through standardized interfaces, and their input-output formats are fully decoupled from the upper-level reasoning logic. Consequently, as frontier visual foundation models advance, the perception bottleneck of the system can be directly alleviated without modifying any design of the upper-level framework. This modular evolution capability is one of the core advantages of our architecture.

\subsection{Spatial Primitive Usage Across Benchmarks}
\label{subsec:appendix_primitive_usage}

Table~\ref{tab:appendix_primitive_usage} reports the share of available generated programs that use each category of spatial primitives at least once. A program can use several categories, so the percentages can overlap.

\begin{table}[t]
\centering
\begin{tabular}{@{}lrrrr@{}}
\toprule
Benchmark & Traces & Persp. & Planar & Metric \\
\midrule
MindCube-tiny & 1,050 & 99.2 & 45.9 & 8.6 \\
MMSI-Bench & 596 & 85.9 & 74.7 & 4.0 \\
VSI-Bench-tiny & 392 & 11.0 & 29.3 & 61.7 \\
\bottomrule
\end{tabular}
\caption{Share of program traces using perspective, planar, or metric primitives (\%).}
\label{tab:appendix_primitive_usage}
\end{table}

\subsection{Reproducibility and Stability Analysis}
\label{subsec:appendix_stability}

For any agent framework that involves multiple rounds of VLM calls and tool interactions, the stability of its results is a central concern: the probabilistic generation mechanism of VLMs can introduce high variance into the final performance. To assess the robustness of our framework, we conduct a systematic verification from two complementary perspectives: reproducibility safeguards and repeated-run stability.

\paragraph{Reproducibility Safeguards.}
We adopt several engineering measures to make our results as reproducible as possible:

\begin{itemize}
  \item \textbf{Version Locking.} All main experiments of CogSpace invoke the snapshot model \texttt{qwen3.5-plus-2026-02-15} through the Alibaba Cloud Bailian platform. This snapshot fixes the model weights, eliminating result drift caused by online model iteration. The API follows the DASHSCOPE-compatible OpenAI format.
  \item \textbf{Greedy Decoding.} We uniformly adopt greedy decoding (\texttt{temperature=0}) across all LLM inference stages.
  \item \textbf{Deterministic Computation Isolation.} As described in the main paper, our framework strictly decouples perception, reasoning, and computation. All geometric measurements and spatial operations are delegated to an independent code execution engine; its outputs are deterministic and unaffected by the probabilistic nature of LLM generation.
  \item \textbf{Deterministic Inference and Caching of Visual Experts.} The underlying visual expert models are deployed on local GPUs in deterministic inference mode. Their outputs---i.e., the construction results of the Spatial Mirror---can be cached and reused across runs, further ensuring the consistency of Spatial Mirror construction while substantially reducing the computational cost of repeated experiments.
\end{itemize}

\paragraph{Repeated-Run Stability.}
Building upon the above reproducibility configuration, we further verify the stability of our system across multiple independent runs. Specifically, on the representative MindCube-tiny dataset, under the same configuration as in Table~\ref{tab:agent_comparison}, we run the framework $N=5$ times with different random seeds. The mean and standard deviation of each sub-task and the overall accuracy are reported in Table~\ref{tab:appendix_stability}.

\begin{table}[!htbp]
\centering
\begin{tabular}{lc}
\toprule
Metric & CogSpace (Ours) \\
\midrule
Rotation & 64.4$\pm$0.4 \\
Among & 77.9$\pm$0.6 \\
Around & 81.8$\pm$0.5 \\
\midrule
Overall & \textbf{76.2$\pm$0.4} \\
\bottomrule
\end{tabular}
\caption{Stability analysis over 5 independent runs on MindCube-tiny (snapshot model \texttt{qwen3.5-plus-2026-02-15}, greedy decoding). Values are mean$\pm$std accuracy (\%).}
\label{tab:appendix_stability}
\end{table}

\begin{table*}[!t]
\centering
\begin{tabular}{@{}lrrrrrr@{}}
\toprule
Baseline & CogSpace acc. (\%) & Baseline acc. (\%) & CogSpace only & Baseline only & Gain (pp) & Exact $p$ \\
\midrule
Direct CoT & 74.95 & 50.67 & 403 & 148 & $+24.29$ & $2.83\times10^{-28}$ \\
GCA & 74.95 & 68.10 & 231 & 159 & $+6.86$ & $3.13\times10^{-4}$ \\
\bottomrule
\end{tabular}
\caption{Two-sided exact McNemar tests on 1,050 paired MindCube-tiny questions. The \emph{CogSpace only} and \emph{Baseline only} columns count questions answered correctly by one method alone. Gains are in percentage points.}
\label{tab:appendix_paired_significance}
\end{table*}

The results show that the standard deviation of the overall accuracy over 5 runs is 0.4 percentage points, and the standard deviation of each sub-task is at most 0.6 percentage points, indicating that our framework exhibits very high stability across multiple runs. This low-variance property directly benefits from our core architectural design: the decoupling of perception, reasoning, and computation physically isolates deterministic geometric computation from probabilistic language reasoning. Even if minor floating-point-level uncertainty may still exist at the API call level, its impact is fully absorbed by the deterministic computation pipeline and does not propagate to the final answer.

\paragraph{Confidence Interval on 3DSRBench.}
On the 2,616 evaluated 3DSRBench questions, CogSpace achieved 70.68\% accuracy, with a 95\% Wilson confidence interval of 68.91\% to 72.39\%.

\paragraph{Paired Evaluation on MindCube-tiny.}
Table~\ref{tab:appendix_paired_significance} reports the paired comparisons with direct CoT and GCA. Each comparison uses predictions on the same questions from a single evaluation run.

\subsection{API Modality Ablation: Video vs. Multi-Image Inputs}
\label{subsec:appendix_modality_ablation}

\begin{figure*}[!t]
  \centering
  \includegraphics[width=\linewidth,height=0.8\textheight,keepaspectratio]{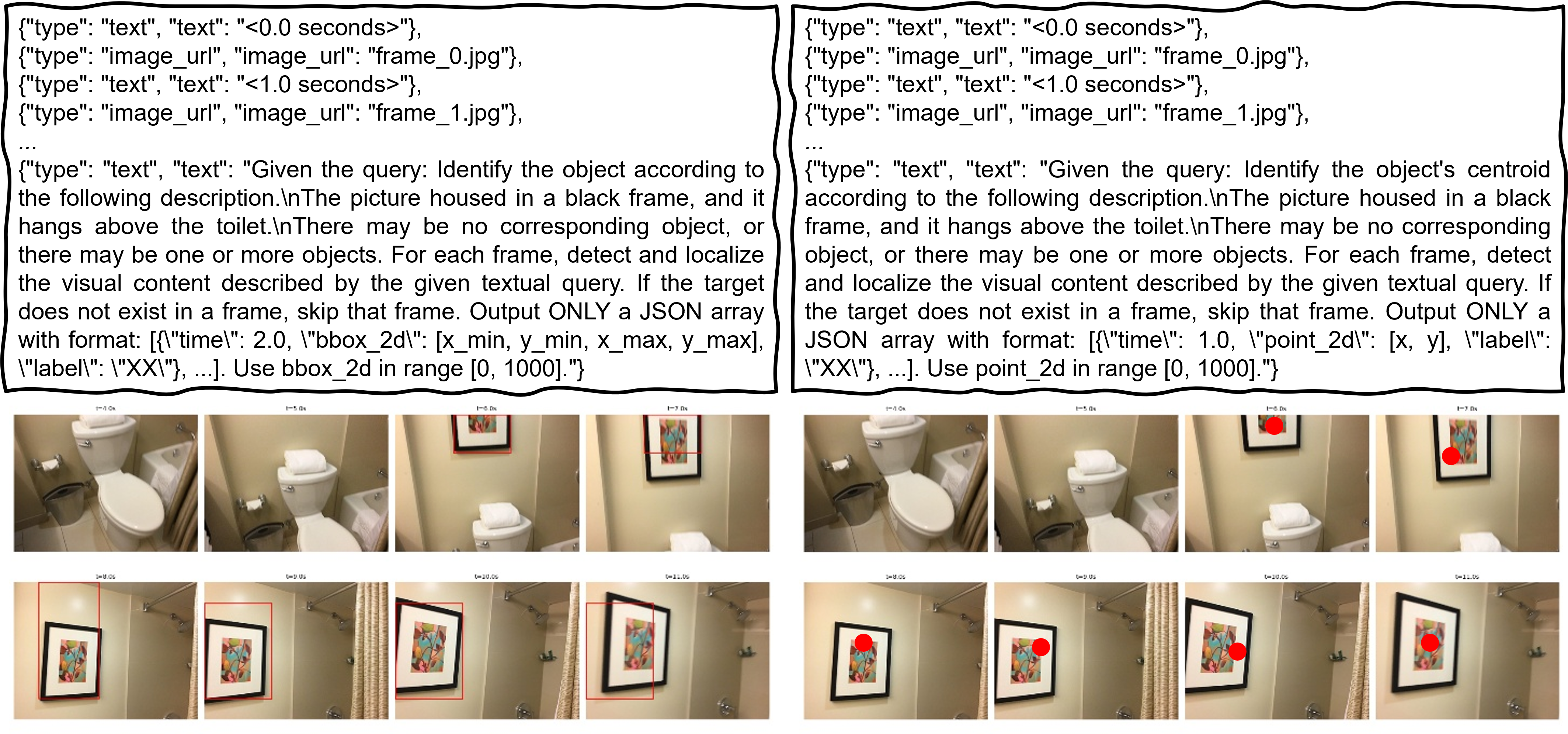}
  \caption{Case study of 2D Hints. Interleaved text-image prompts provide stable temporal indexing, while point-level hints improve grounding robustness for segmentation in the feedback loop.}
  \label{fig:2dhint_case}
\end{figure*}

When invoking large vision-language models (e.g., Qwen3-VL \cite{bai2025qwen3vltechnicalreport}) through APIs, two input modalities are available: \textbf{Video} and \textbf{Multi-Image}. These modalities differ in visual encoding and temporal processing.

\begin{itemize}
  \item \textbf{Video modality.} This modality provides higher temporal compression efficiency. In the official Qwen3-VL implementation, temporal features are compressed by a factor of 2, and text-based time stamps are inserted between frames. This mechanism reduces visual token consumption and is beneficial for long-video or large-scale sampling scenarios.
  \item \textbf{Multi-image modality.} This modality does not apply temporal feature compression and more importantly, it allows fine-grained insertion of custom text tags between frames (e.g., \texttt{<frame\_1>} or \texttt{<view\_1>}), which is essential for our 2D Hints design.
\end{itemize}

Based on this distinction, we adopt the following protocol. For frame-sampling ablations (e.g., on VSI-Bench \cite{yang20252025ieeecv} and SQA3D \cite{ma2022sqa3d}), where only frame distribution is evaluated and no fine-grained 2D tags are required, we use the lower-cost \textbf{Video} modality. For main experiments and core tasks that require 2D Hints, we use \textbf{Multi-Image} inputs.

As shown in Table~\ref{tab:appendix_modality_ablation}, under 32 time uniformly sampled frames on 10\% of VSI-Bench, Multi-Image achieves stronger performance with a larger token budget.

\begin{table}[!htbp]
\centering
\begingroup
\small
\setlength{\tabcolsep}{1mm}
\begin{tabular}{@{}lcc@{}}
\toprule
Property & Video & Multi-Image \\
\midrule
Token Compression & Yes (2$\times$) & No \\
Pixel Resolution Limit$^*$ & [262144, 786432] & [262144, 1310720] \\
Custom Inter-frame Tags & No & Yes \\
VSI-Bench score & 54.98\% & \textbf{59.90\%} \\
\bottomrule
\end{tabular}
\endgroup
\caption{Modality ablation on Qwen3-VL-8B-Instruct (VSI-Bench 10\%) via API. Pixel Resolution Limit$^*$ in the official API interface is used to control the visual token budget, and it has different meanings under different calling modalities.}
\label{tab:appendix_modality_ablation}
\end{table}

\subsection{Validation of Dataset Subset Sampling}

In frame-sampling experiments, we evaluate on subsets of VSI-Bench and SQA3D. To verify that the observed relative gains remain representative, we further run full-dataset baselines under the Qwen3-VL-8B-Instruct video-input setting. Results are shown in Table~\ref{tab:appendix_subset_validation}.

\begin{table}[!htbp]
\centering
\begingroup
\setlength{\tabcolsep}{1mm}
\begin{tabular}{@{}lccc@{}}
\toprule
Dataset & \shortstack{Evaluation\\Scale} & \shortstack{Number of\\Samples} & Score/EM-1 (\%) \\
\midrule
VSI-Bench & 10\% & 513 & 54.98\% \\
VSI-Bench & Tiny & 392 & 53.69\% \\
VSI-Bench & 100\% Full & 5130 & 56.25\% \\
\midrule
SQA3D-val & 10\% & 326 & 52.45\% \\
SQA3D-val & 100\% Full & 3261 & 52.59\% \\
\bottomrule
\end{tabular}
\endgroup
\caption{Calibration results between subset and full-set evaluation. VSI-Bench uses an aggregate score and SQA3D uses EM-1.}
\label{tab:appendix_subset_validation}
\end{table}

Given the relatively large sample count in our selected benchmarks, the 10\% split is already comparable to many standalone benchmark sizes. Table~\ref{tab:appendix_subset_validation} shows no extreme deviation between 10\% and full-set evaluation. Therefore, the relative performance trends observed in our large-scale frame-sampling and mechanism ablations can be safely generalized to full evaluation sets.

\subsection{Implementation Details of 2D Hints and Case Study}

Our external Spatial Mirror relies on parameterized perception proposals, and \textbf{2D Hints} are a key implementation component. This mechanism leverages the strong progress of current VLMs in 2D spatiotemporal grounding.

\paragraph{Spatiotemporal Localization Strategy}
\begin{itemize}
  \item \textbf{Temporal dimension (interleaved text-image inputs).} Native video input often fails to support accurate frame-level localization due to temporal compression. Therefore, instead of a single video input, we adopt an interleaved text-image message format. By injecting explicit timestamp tags (e.g., \texttt{<1.0 seconds>} or \texttt{<frame\_1>}) before each frame, we substantially improve frame-level indexing reliability.
  \item \textbf{Spatial dimension (2D point prompts instead of boxes).} Conventional grounding pipelines favor box outputs. However, downstream expert models (e.g., SAM 3 \cite{carion2025arxivprepr}) are boundary-sensitive, and VLM-predicted boxes may be shifted. To improve robustness, we predict \textbf{2D point prompts} (target center points) and pass them to segmentation models. In practice, because expert models already perform well with open-vocabulary segmentation, 2D Hints are mainly used for refinement in the feedback stage.
\end{itemize}

\paragraph{Case Study}
The following example Figure \ref{fig:2dhint_case} illustrates our interleaved text-image prompt structure for 2D Hints and the performance differences between two 2D visual grounding approaches in real scenarios. VLM-predicted bounding boxes can exhibit unstable shifts.

\section{Benchmark Details and Additional Analysis}
\label{sec:appendix_benchmark}

\begin{table*}[!t]
\centering
\begingroup
\small
\setlength{\tabcolsep}{1mm}
\begin{tabular}{lcccccccccc}
\toprule
 & \multicolumn{5}{c}{Numeric} & \multicolumn{5}{c}{Multiple Choice} \\
\cmidrule(lr){2-6} \cmidrule(lr){7-11}
Model & Obj. Cnt & Abs. Dist & Obj. Size & Room Size & NA Avg & Rel. Dist & Rel. Dir & Route & Order & MC Avg \\
\midrule
InternVL3-78B & 71.2 & 53.7 & 44.4 & 39.5 & 52.5 & 55.9 & 39.5 & 28.9 & 54.5 & 47.1 \\
Qwen2.5-VL-32B & 17.4 & 22.0 & 40.0 & 36.2 & 29.1 & 38.7 & 30.4 & 34.5 & 31.1 & 33.3 \\
LLaVA-OneVision-72B & 43.5 & 23.9 & 57.6 & 37.5 & 41.7 & 42.5 & 39.9 & 32.5 & 44.6 & 41.2 \\
GPT-4o & 43.1 & 34.1 & 68.6 & 64.2 & 51.8 & 48.3 & 43.1 & 29.4 & 51.3 & 45.6 \\
GPT-5 & 53.3 & 34.4 & 73.3 & 47.5 & 53.9 & 63.7 & 48.6 & 50.2 & 68.9 & 58.1 \\
Gemini-2.5-Pro & 46.0 & 37.3 & 68.7 & 54.3 & 52.4 & 61.9 & 43.9 & 47.4 & 68.7 & 55.5 \\
Qwen3.5-plus & 54.8 & 43.4 & 69.9 & 58.4 & 57.1 & 64.8 & 68.9 & 43.0 & 70.2 & 66.1 \\
SpaceLLaVA-13B & 27.3 & 24.1 & 31.2 & 14.7 & 26.3 & 31.3 & 30.9 & 18.6 & 23.0 & 28.1 \\
SpaceQwen2.5VL-3B & 16.8 & 2.9 & 26.1 & 11.5 & 15.2 & 34.6 & 40.3 & 29.4 & 24.6 & 33.9 \\
SpatialBot-Phi2-3B & 42.3 & 16.5 & 10.4 & 4.2 & 18.5 & 30.7 & 36.5 & 29.4 & 24.6 & 31.3 \\
SpaceR & 44.5 & 24.7 & 53.5 & 37.3 & 40.7 & 41.9 & 46.1 & 29.3 & 54.8 & 45.8 \\
Spatial-MLLM & 65.3 & 34.8 & 63.1 & 45.1 & 52.7 & 41.3 & 46.2 & 33.5 & 46.3 & 43.8 \\
CogSpace(ours) & 68.5 & 72.7 & 53.1 & 73.0 & 64.7 & 65.9 & 78.6 & 61.9 & 75.2 & 72.9 \\
\bottomrule
\end{tabular}%
\endgroup
\caption{Detailed sub-task results on VSI-Bench.}
\label{tab:vsi_detail}
\end{table*}

\begin{table*}[!t]
\centering
\begingroup
\small
\setlength{\tabcolsep}{1mm}
\begin{tabular}{lcccccccccc}
\toprule
 & \multicolumn{7}{c}{Position} & \multicolumn{3}{c}{Motion} \\
\cmidrule(lr){2-8} \cmidrule(lr){9-11}
Model & Cam-Cam & Obj-Obj & Reg-Reg & Cam-Obj & Obj-Reg & Cam-Reg & Pos Avg & Cam Mot & Obj Mot & Mot Avg \\
\midrule
InternVL3-78B & 34.4 & 23.4 & 32.1 & 12.8 & 37.6 & 26.5 & 27.8 & 28.4 & 31.6 & 30.0 \\
Qwen2.5-VL-32B & 24.7 & 26.6 & 29.6 & 22.1 & 32.9 & 31.3 & 27.8 & 18.9 & 35.5 & 27.3 \\
LLaVA-OneVision-72B & 43.0 & 31.9 & 33.3 & 30.2 & 37.6 & 38.6 & 35.8 & 13.5 & 32.9 & 23.3 \\
GPT-4o & 34.4 & 24.5 & 23.5 & 19.8 & 37.6 & 27.7 & 28.0 & 35.1 & 36.8 & 36.0 \\
GPT-5 & 43.0 & 35.1 & 32.1 & 48.8 & 42.4 & 51.8 & 42.1 & 32.4 & 36.8 & 34.6 \\
Gemini-2.5-Pro & 39.7 & 31.9 & 39.5 & 45.3 & 35.2 & 43.3 & 39.0 & 36.4 & 30.2 & 33.3 \\
Qwen3.5-plus & 33.3 & 25.5 & 32.1 & 33.7 & 41.2 & 45.8 & 35.1 & 44.6 & 30.3 & 37.3 \\
CogSpace(ours) & 66.7 & 44.7 & 45.1 & 66.7 & 52.9 & 54.2 & 55.4 & 62.2 & 31.6 & 46.7 \\
\bottomrule
\end{tabular}%
\endgroup
\caption{Detailed sub-task results on MMSI-Bench.}
\label{tab:mmsi_detail}
\end{table*}

To systematically and quantitatively evaluate the models' capabilities and generalization in 3D spatial reasoning and visual spatial intelligence, we construct a comprehensive evaluation system encompassing multiple mainstream benchmarks across diverse task types and capability dimensions. This system covers tasks ranging from basic spatial perception (e.g., distance measurement) and spatial relationship inference based on direct observations (e.g., relative position), to high-level tasks demanding counterfactual imagination and multi-step complex reasoning (e.g., perspective taking and route planning). Regarding perspective types, it includes both the common egocentric perspective and the more challenging allocentric perspective. Input modalities include single images, multi-view sequences, and videos, with scenarios spanning indoor and outdoor environments at different scales, featuring diverse task formats to evaluate the agent's spatial intelligence in both breadth and depth.

\subsection{VSI-Bench}

\textbf{VSI-Bench} is a video-based visual spatial intelligence benchmark containing more than 5,000 QA pairs from 288 egocentric videos, designed to systematically evaluate MLLMs in spatial understanding. It defines eight tasks grouped into three categories: (1) \textbf{spatial configuration} tasks (e.g., object count, relative distance, relative direction, route planning), which resemble human spatial cognition tests and require single-step or multi-step reasoning with spatial imagination; (2) \textbf{measurement estimation} tasks (e.g., object size, room size, absolute distance), which test geometric perception; and (3) \textbf{spatiotemporal} tasks (appearance order), which evaluate temporal memory.

All evaluations are conducted in zero-shot settings with greedy decoding for reproducibility. In main experiments, we use 64 input frames selected by our spatially uniform sampling strategy and report multiple-choice accuracy (MCA) and mean relative accuracy (MRA), following the official protocol. To handle free-form outputs from large models, we adopt fuzzy option matching to ensure fair scoring. VSI-Bench also provides VSI-Bench-tiny (about 400 questions), used for fast iteration in our sampling analysis, while main results are reported on the full set. A key property of this benchmark is its emphasis on failures in egocentric-allocentric transformation, where models tend to over-rely on the current view and infer incorrect spatial relations. Its open metadata also supports geometry-grounded analyses for error tracing.

Detailed sub-task metrics are reported in Table~\ref{tab:vsi_detail}. Owing to the metric-level modeling ability of our Spatial Mirror, the agent can directly query more accurate numerical signals from external visual experts, yielding strong performance on most quantitative perception tasks. For object-size estimation, performance is constrained by our strict outlier rejection strategy, which is adopted to preserve topology-level precision in the Spatial Mirror. Under our decoupled design, this bottleneck is expected to improve with future advances in computer vision backbones. On qualitative tasks, the performance gain is even more significant than on quantitative tasks.

\subsection{MindCube}

\textbf{MindCube} is designed to evaluate whether vision-language models can build internal spatial mental models under limited viewpoints. It contains over 20,000 paired image-question samples and focuses on spatial modeling (position), viewpoint orientation (direction), and mental simulation (hypothetical action-based reasoning). We use the official \textbf{MindCube-tinybench} subset (1,050 independent questions), which preserves the full task design, including three camera motion patterns (rotation, around, among), diverse viewpoint-query types, and multiple hypothetical actions (translation, rotation, and their combinations). Scene layouts include both linear and non-linear structures to increase diversity.

We strictly follow the official protocol, use at most four input images (without interpolation), and report standard accuracy and standard deviation. Open metadata also enables geometry-grounded analysis for error tracing and ablation studies. The main results show a relatively lower accuracy on the Rotation sub-task. We attribute this to two factors: first, under this setting, the restricted viewpoints with insufficient overlap lead to suboptimal global reconstruction; second, this benchmark adopts overly idealized assumptions for this task---the camera is assumed to be completely fixed with an exact 90-degree rotation, and the object orientations are assumed to lie on a single straight line. Nevertheless, CogSpace leads substantially on the Among (77.9) and Around (81.8) sub-tasks, and its superior overall performance demonstrates stronger general spatial reasoning capability.

\subsection{MMSI-Bench}

\textbf{MMSI-Bench} is a multi-image spatial-intelligence VQA benchmark with 1,000 challenging multiple-choice questions. Tasks are organized around three core spatial elements (camera, object, and region), emphasizing their positions, attributes, and motions. We evaluate two major task families: \textbf{position} and \textbf{motion}. The position family includes six types (camera-camera, camera-object, camera-region, object-object, object-region, region-region), and motion includes two types (camera and object). All questions require cross-image reasoning and cannot be solved from a single image.

Detailed subcategory metrics are reported in Table~\ref{tab:mmsi_detail}. The strongest open-source model reaches around 30\% accuracy, and OpenAI o3 reaches 41\%, while our method outperforms general and 3D dedicated MLLMs on nearly all metrics. Notably, MMSI-Bench involves region-level concepts. In practice, we model regions as standard entities, which is reasonably effective for many multi-room indoor scenes because SAM 3 supports concept-driven segmentation and our Spatial Mirror can still capture inter-room topology. However, relation reasoning within regions remains limited. Dynamic scenes with object motion are also challenging for the current Spatial Mirror and are left for future work.

\subsection{BLINK}

\textbf{BLINK} evaluates core visual abilities of MLLMs, with emphasis on perceptual capacities that are often under-covered in conventional benchmarks. We use two space-related test splits: multi-view reasoning and relative depth estimation. Multi-view reasoning tests understanding of camera motion and viewpoint transformation, while relative depth estimation evaluates perspective and spatial commonsense understanding in real scenes.

Table~\ref{tab:main_results} reports results, where our agent shows a substantial gain in camera-motion perception. Relative-depth performance is mainly limited by the 2D visual grounding quality of the base foundation model.

\subsection{3DSRBench}

\textbf{3DSRBench} is designed for 3D spatial reasoning, containing 2,772 human-annotated questions: 2,100 VQA samples from MS-COCO images and 672 VQA samples from HSSD-rendered multi-view synthetic images. It covers common and uncommon viewpoints and includes rich open-vocabulary entities (e.g., rigid objects, humans, animals, and complex semantics such as logos on cars or arrows on billboards), significantly increasing task difficulty. Tasks are divided into four categories and twelve subtypes, including height, position, direction, and multi-object relation reasoning, each involving different 3D attribute combinations (e.g., object location, ground plane, camera pose, and object orientation).

Table~\ref{tab:main_results} shows that our method achieves the highest reported scores on the three evaluated 3DSRBench subtasks. We exclude the height sub-task from our evaluation, as it primarily consists of single-image questions that are answerable by direct visual commonsense and do not require the multi-view spatial reasoning our framework is designed to support. This subset therefore falls outside the scope of our spatial-intelligence focus.

\subsection{RoboSpatial-Home}

\textbf{RoboSpatial-Home} is a spatial reasoning benchmark for robot scene understanding in real indoor environments, containing 350 RGB-D-based questions. We focus on two capabilities: (1) \textbf{spatial configuration}, which determines relative object locations; and (2) \textbf{spatial compatibility}, which evaluates whether an object can be reasonably placed in a target area. Both are formulated as VQA tasks, and we report the accuracy of configuration and compatibility, following the official protocol.

\subsection{CV-Bench}

\textbf{CV-Bench} repurposes standard visual benchmarks into natural-language questions to test fundamental 2D/3D understanding. We use the 3D fundamental-understanding subset and evaluate depth order and relative distance. Detailed subcategory metrics are reported in Table~\ref{tab:cvbench_detail}.

\begin{table}[t]
\centering
\begin{tabular}{lccc}
\toprule
Model & Depth & Distance & Avg \\
\midrule
InternVL3-78B & 92.8 & 84.3 & 88.6 \\
Qwen2.5-VL-32B & 86.5 & 85.8 & 86.2 \\
LLaVA-OneVision-72B & 82.5 & 79.0 & 80.8 \\
Qwen3.5-plus & 96.0 & 90.3 & 93.2 \\
SpaceLLaVA-13B & 66.8 & 70.2 & 68.5 \\
SpaceQwen2.5VL-3B & 45.4 & 50.0 & 47.7 \\
SpatialBot-Phi2-3B & 77.3 & 60.8 & 69.1 \\
TIGeR & 96.3 & 95.2 & 95.7 \\
CogSpace(ours) & 96.2 & 94.5 & 95.3 \\
\bottomrule
\end{tabular}%
\caption{Detailed sub-task results on CV-Bench (3D subset).}
\label{tab:cvbench_detail}
\end{table}

\subsection{SQA3D}

\textbf{SQA3D} proposes situated QA in 3D scenes. Given scene-scan video inputs, the evaluated model must first localize its situation in the 3D scene (position, orientation, etc.) from textual descriptions, then reason over the surrounding environment to answer the query. This is a video-and-language benchmark. We randomly sample a 10\% subset (345 samples) from its test split to further evaluate cross-dataset effectiveness of the proposed spatially uniform sampling strategy. Due to known limitations of this benchmark \cite{ma2026real3dqa}, we do not include it in the main result table.

\section{Additional Qualitative Case Studies}
\label{sec:appendix_case_studies}

\begin{figure*}[!tp]
  \centering
  \includegraphics[width=\linewidth,height=0.86\textheight,keepaspectratio]{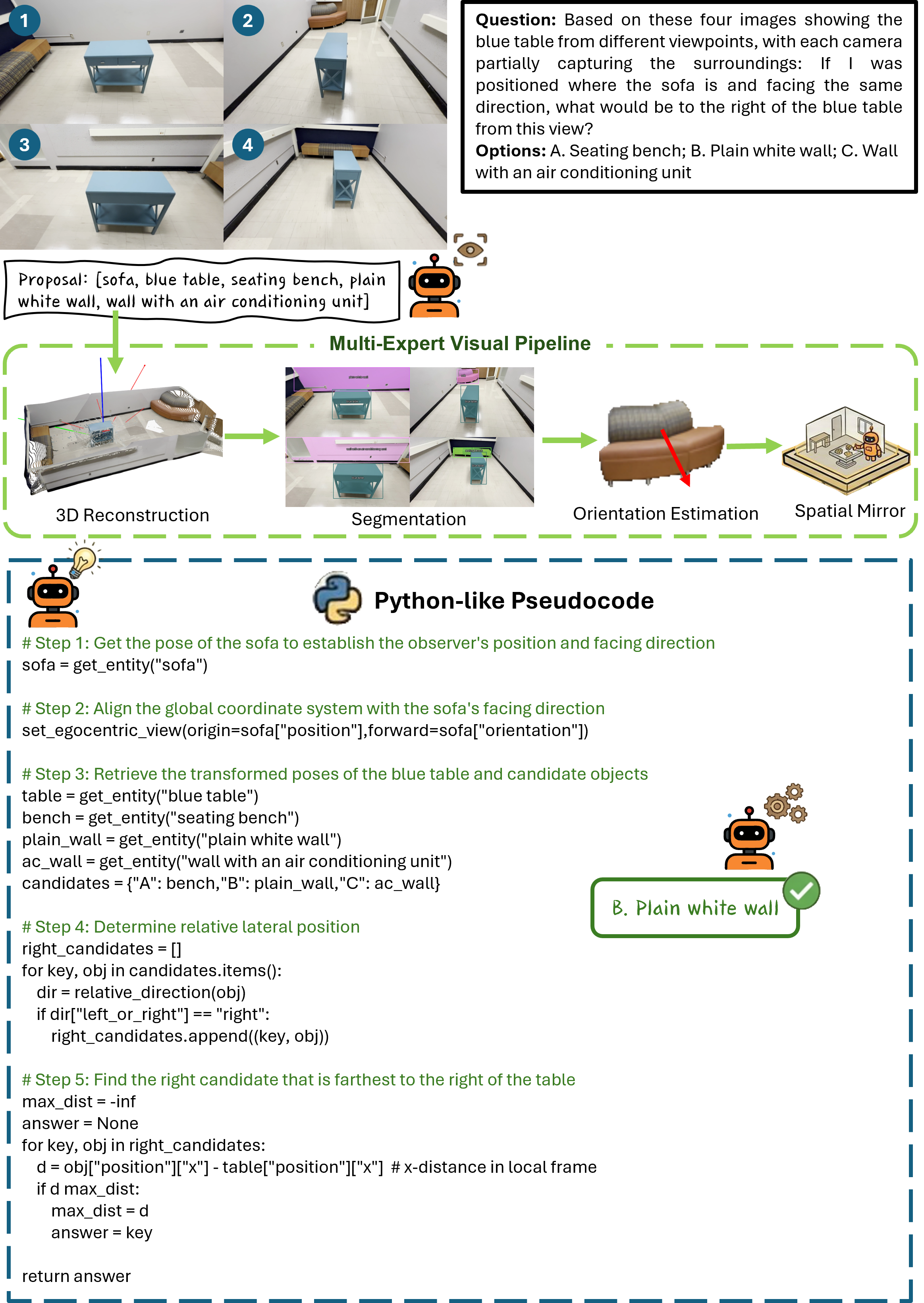}
  \caption{Qualitative Case 1. Object-centric spatial relationship reasoning under limited viewpoints.}
  \label{fig:case1}
\end{figure*}

\begin{figure*}[p]
  \centering
  \includegraphics[width=\linewidth,height=0.86\textheight,keepaspectratio]{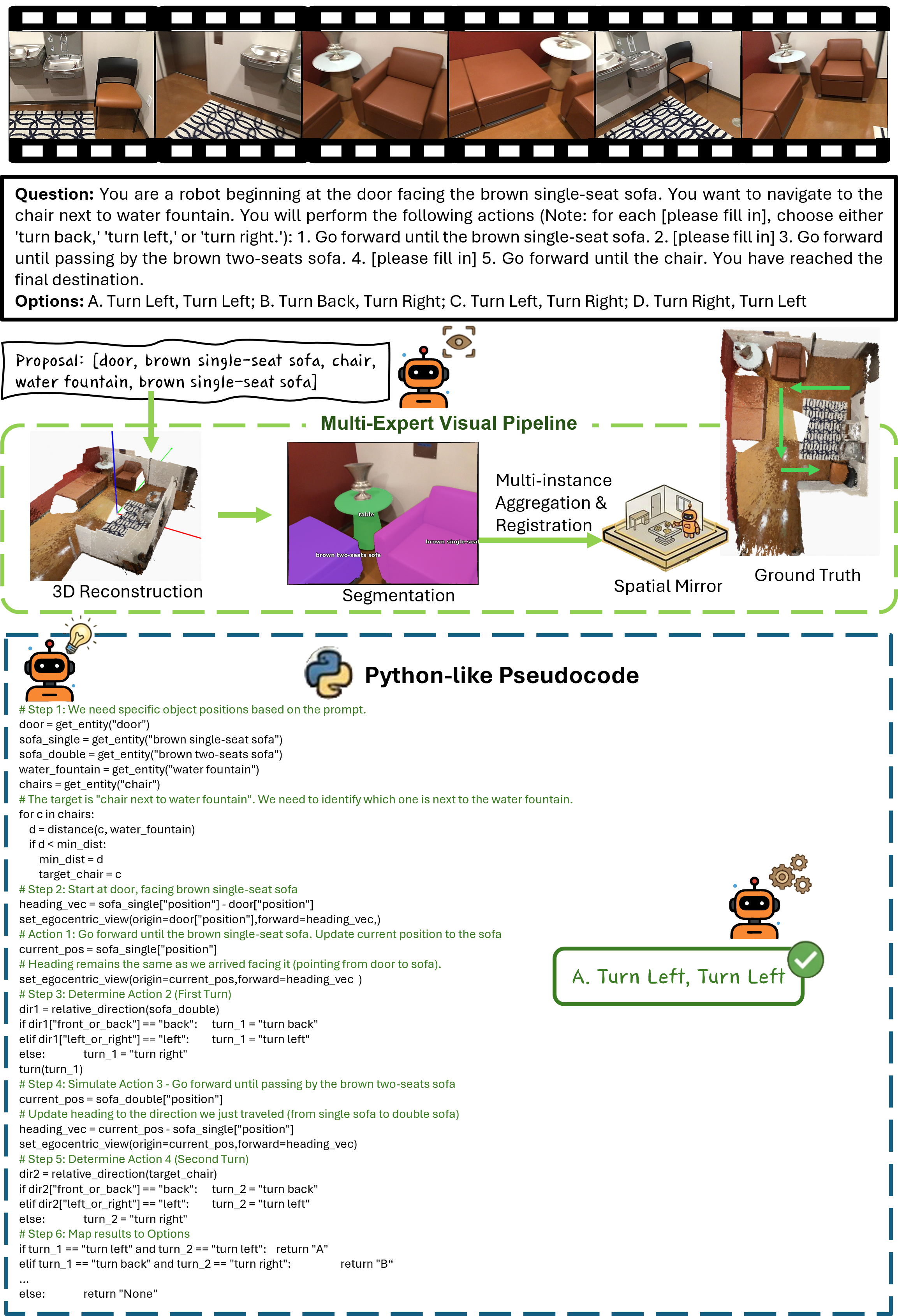}
  \caption{Qualitative Case 2. Multi-step indoor route planning based on viewpoint imagination and reference frame transformation.}
  \label{fig:case2}
\end{figure*}

\begin{figure*}[p]
  \centering
  \includegraphics[width=\linewidth,height=0.86\textheight,keepaspectratio]{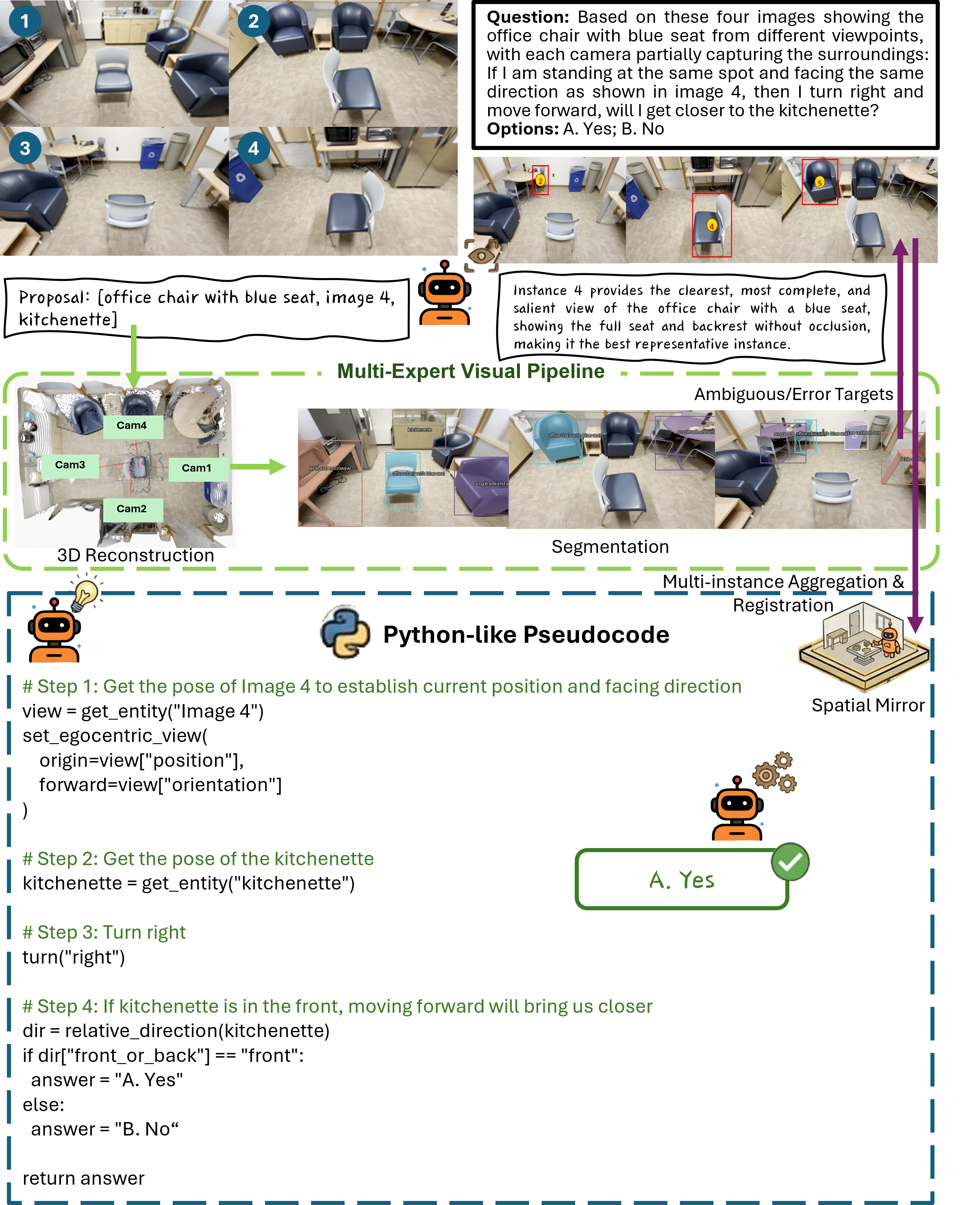}
  \caption{Qualitative Case 3. Spatial mental simulation based on hypothetical actions, demonstrating practical application of the multi-instance disambiguation strategy.}
  \label{fig:case3}
\end{figure*}

\begin{figure*}[p]
  \centering
  \includegraphics[width=\linewidth,height=0.86\textheight,keepaspectratio]{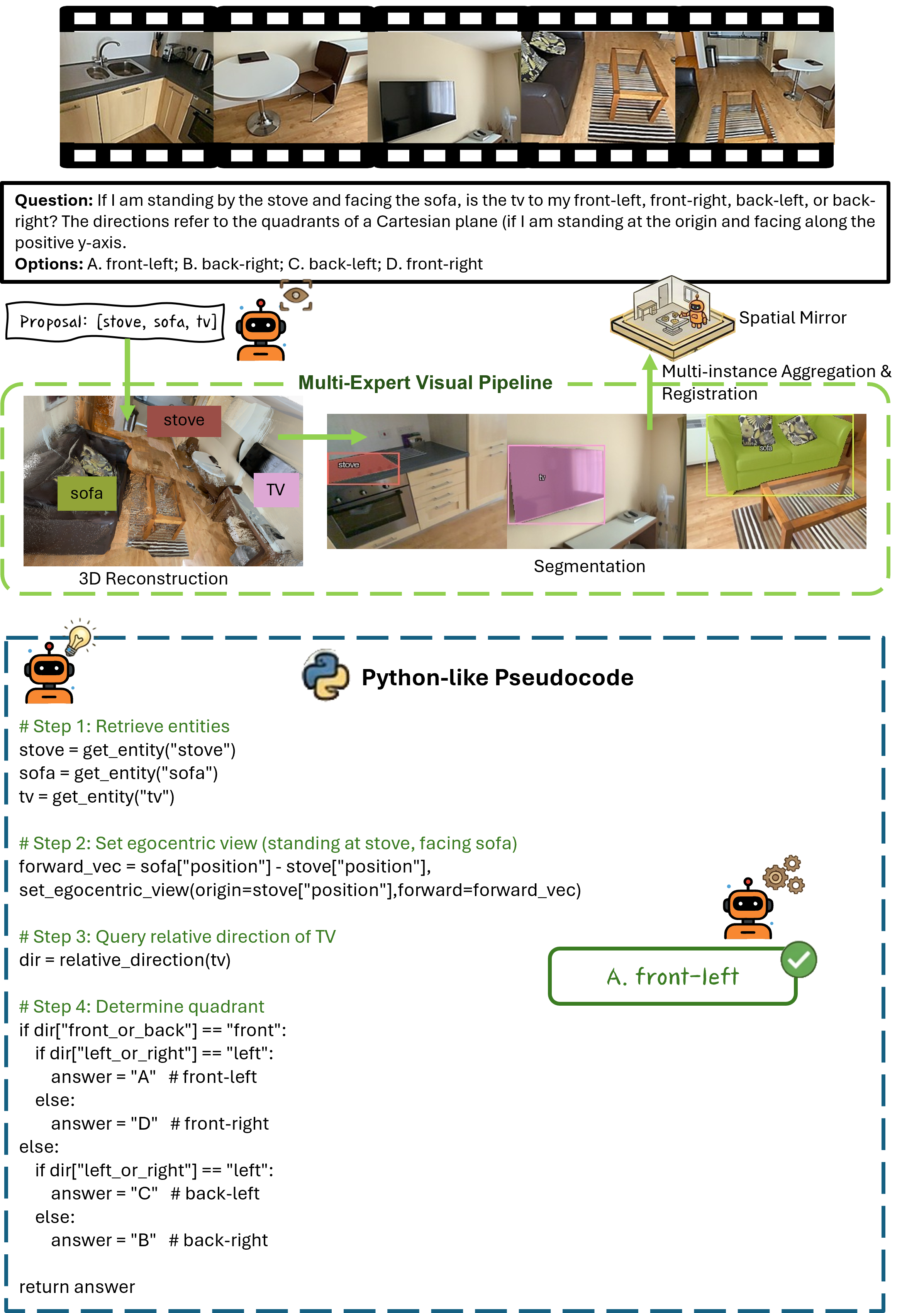}
  \caption{Qualitative Case 4. Layout relationship reasoning dependent on egocentric-allocentric transformation and global spatial consistency understanding.}
  \label{fig:case4}
\end{figure*}

\begin{figure*}[p]
  \centering
  \includegraphics[width=\linewidth,height=0.86\textheight,keepaspectratio]{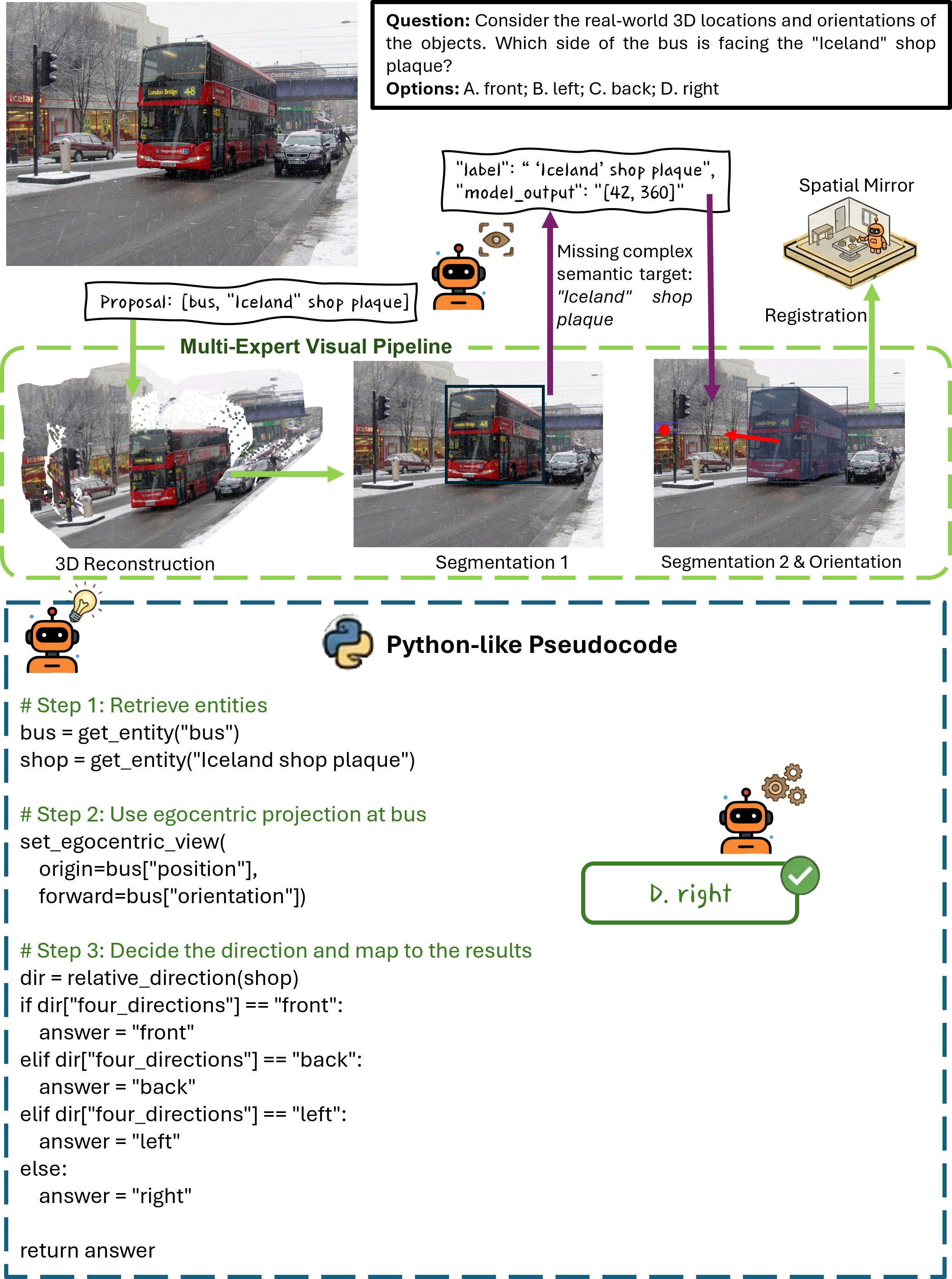}
  \caption{Qualitative Case 5. Object orientation understanding and viewpoint transformation reasoning, demonstrating the effectiveness of 2D Hints in recalling complex compound semantic targets.}
  \label{fig:case5}
\end{figure*}

\begin{figure*}[p]
  \centering
  \includegraphics[width=\linewidth,height=0.43\textheight,keepaspectratio]{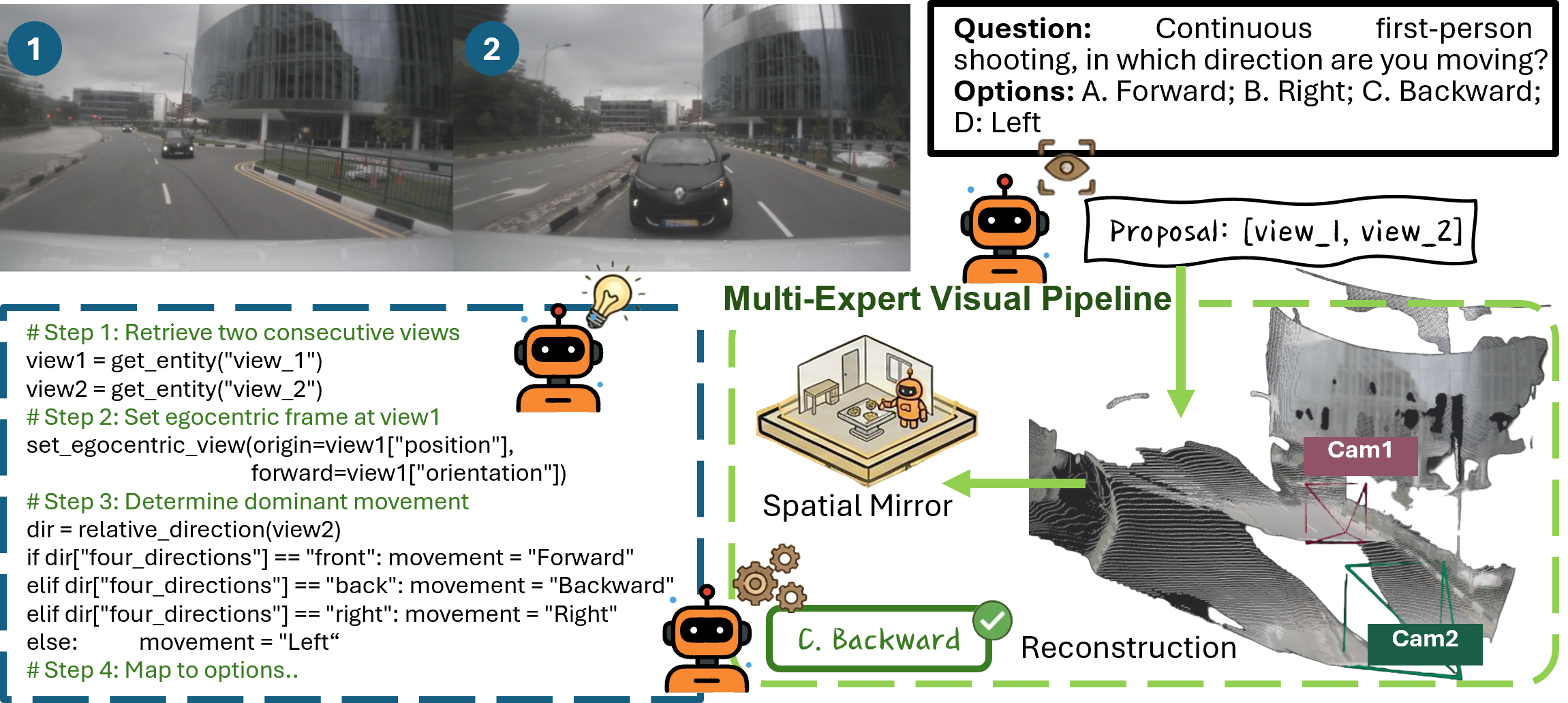}
  \caption{Qualitative Case 6. Camera motion perception with robustness to moving objects.}
  \label{fig:case6}
\end{figure*}

\begin{figure*}[p]
  \centering
  \includegraphics[width=\linewidth,height=0.43\textheight,keepaspectratio]{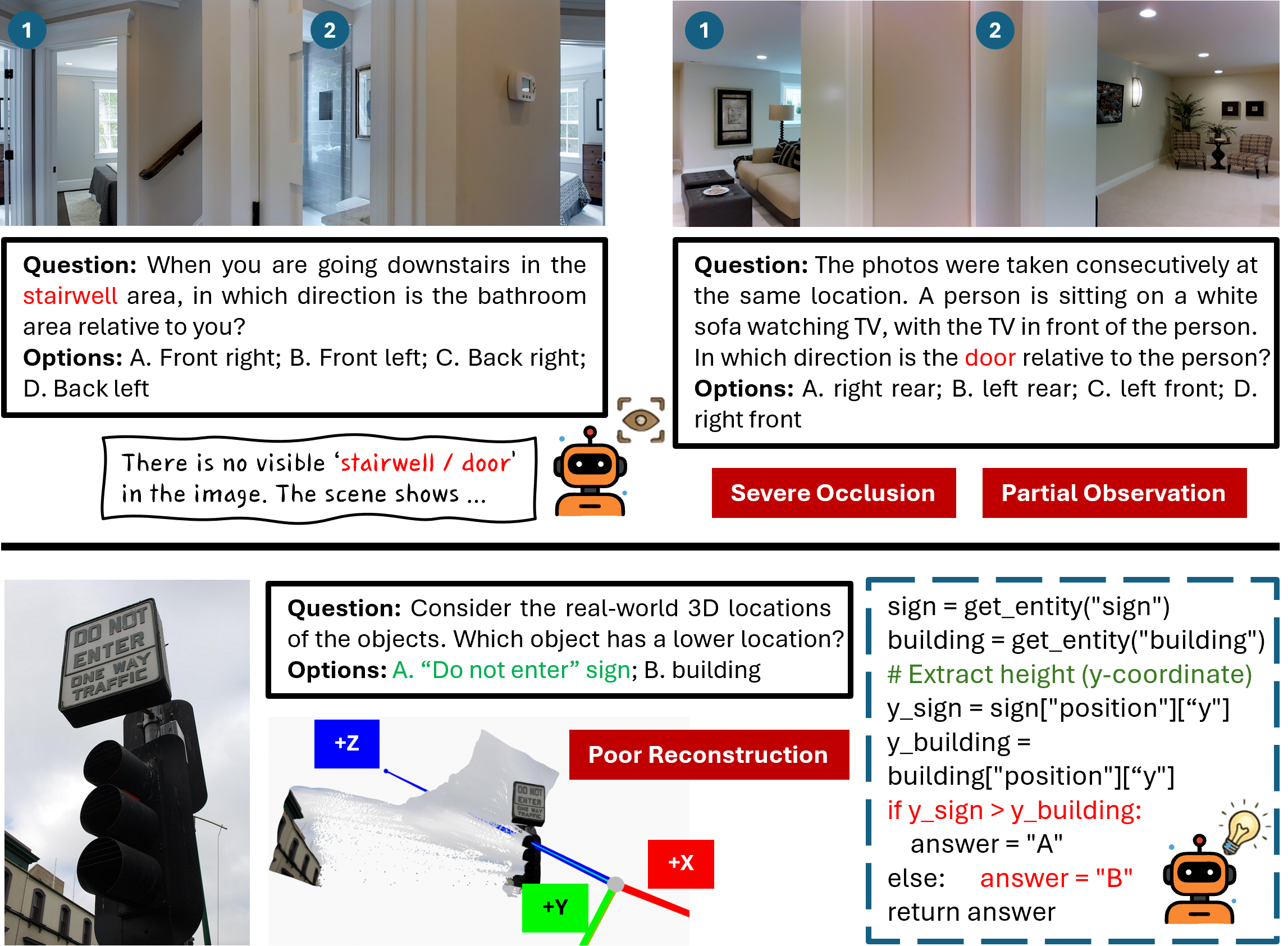}
  \caption{Qualitative Cases 7 and 8: Failure Analysis. These examples highlight failure modes under severe occlusion, partial observations, and reconstruction quality degradation.}
  \label{fig:case7}
\end{figure*}

To provide more direct qualitative evidence, we present several representative cases in Figures~\ref{fig:case1}--\ref{fig:case7}. These cases are drawn from different evaluation benchmarks and cover diverse data modalities, scenes, and task types, showcasing the practical effectiveness of our method from multiple perspectives. In addition, we analyze the failure modes that arise under extreme conditions to provide references for future improvements, as shown in Figure~\ref{fig:case7}.

\section{Prompt Templates for the Agents}
\label{sec:appendix_prompts}

To provide complete transparency into our Decoupled Cognitive Agent framework, we present the exact system prompts used for each module. Our architecture fully isolates perception, reasoning, and computation, which is reflected in the specialized instructions provided to each corresponding agent.

\section{Limitations}
\label{sec:appendix_limitations}

Through extensive experiments, we observe that while the Spatial Mirror provides an accurate foundation for spatial cognition in most scenarios, it still encounters performance bottlenecks under certain extreme conditions.

First, our Spatial Mirror is currently designed primarily for static scenes. Dynamic scenes involving moving objects (e.g., pedestrians and vehicles) introduce additional challenges. In the future, we plan to incorporate temporal modeling and dynamic object tracking to enhance the understanding of dynamic environments.

Second, current 3D reconstruction models still face limitations in large-scale outdoor scenes, particularly regarding detail capture and large-scale consistency. However, owing to our plug-and-play design, this bottleneck can be mitigated as visual reconstruction technologies advance.

Finally, because the Spatial Mirror is fundamentally designed to provide an efficient spatial cognitive foundation ensuring topological accuracy, its capability for spatial reasoning regarding the internal structures of objects remains limited. For instance, in tasks requiring precise comprehension of internal object structures, our model may not provide sufficient detailed information to support complex spatial reasoning. To strengthen this capability, we plan to introduce finer-grained visual expert modules in the future, dedicated to capturing and modeling the internal spatial structures of objects.

\begin{figure*}[p]
  \centering
  \includegraphics[width=\linewidth,height=0.85\textheight,keepaspectratio]{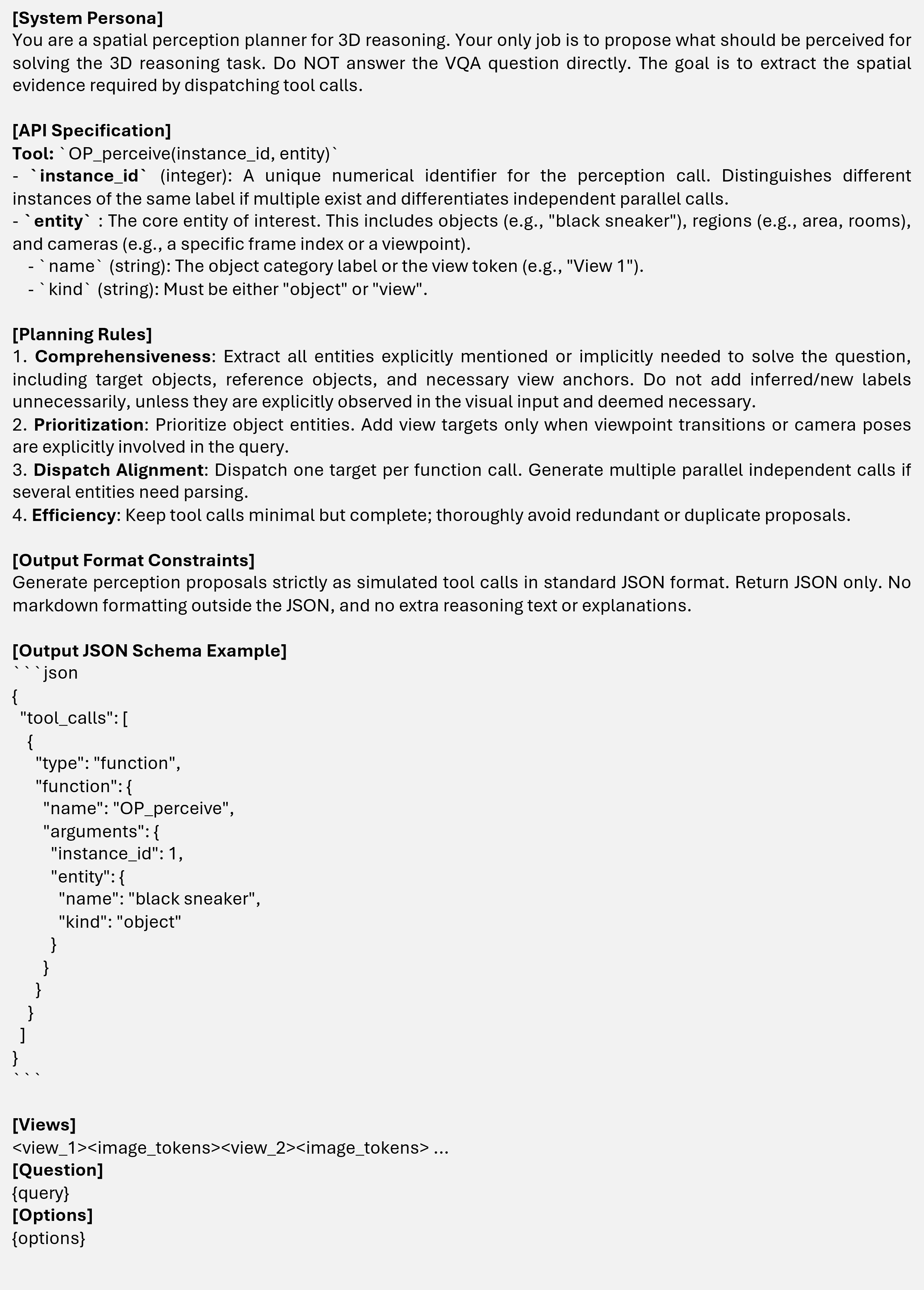}
  \caption{Prompt Template for the Perception Proposal. This agent is strictly tasked with planning essential perception calls (e.g., \texttt{OP\_perceive}) to establish the physical foundation, avoiding direct VQA answering.}
  \label{fig:prompt_proposal}
\end{figure*}

\begin{figure*}[p]
  \centering
  \includegraphics[width=\linewidth,height=0.85\textheight,keepaspectratio]{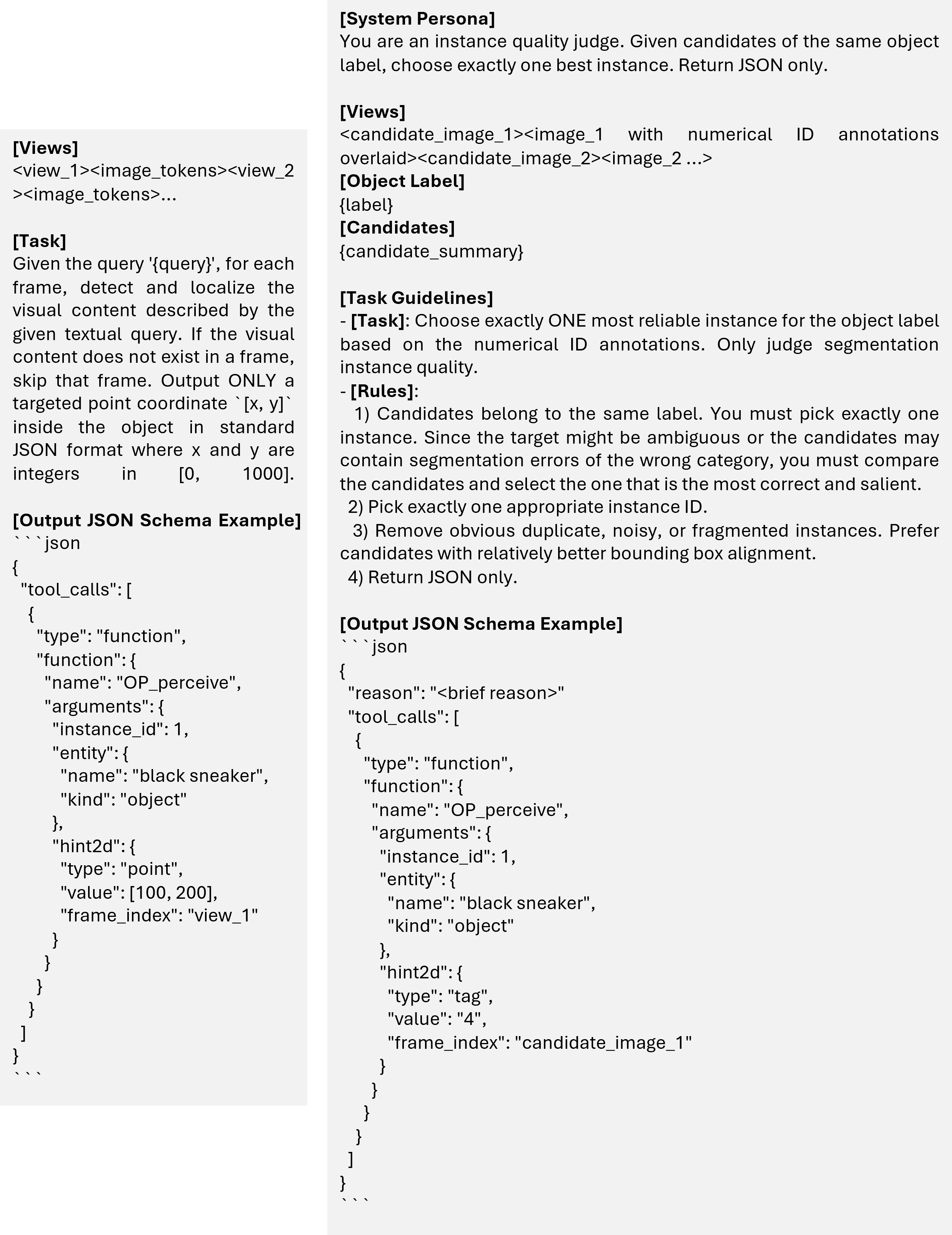}
  \caption{Prompt Template for the 2D Hints. 2D Hints support feedback refinement. Left: Missed Detection Recall; Right: Multi-instance Disambiguation.}
  \label{fig:prompt_hints}
\end{figure*}

\begin{figure*}[p]
  \centering
  \includegraphics[width=\linewidth,height=0.85\textheight,keepaspectratio]{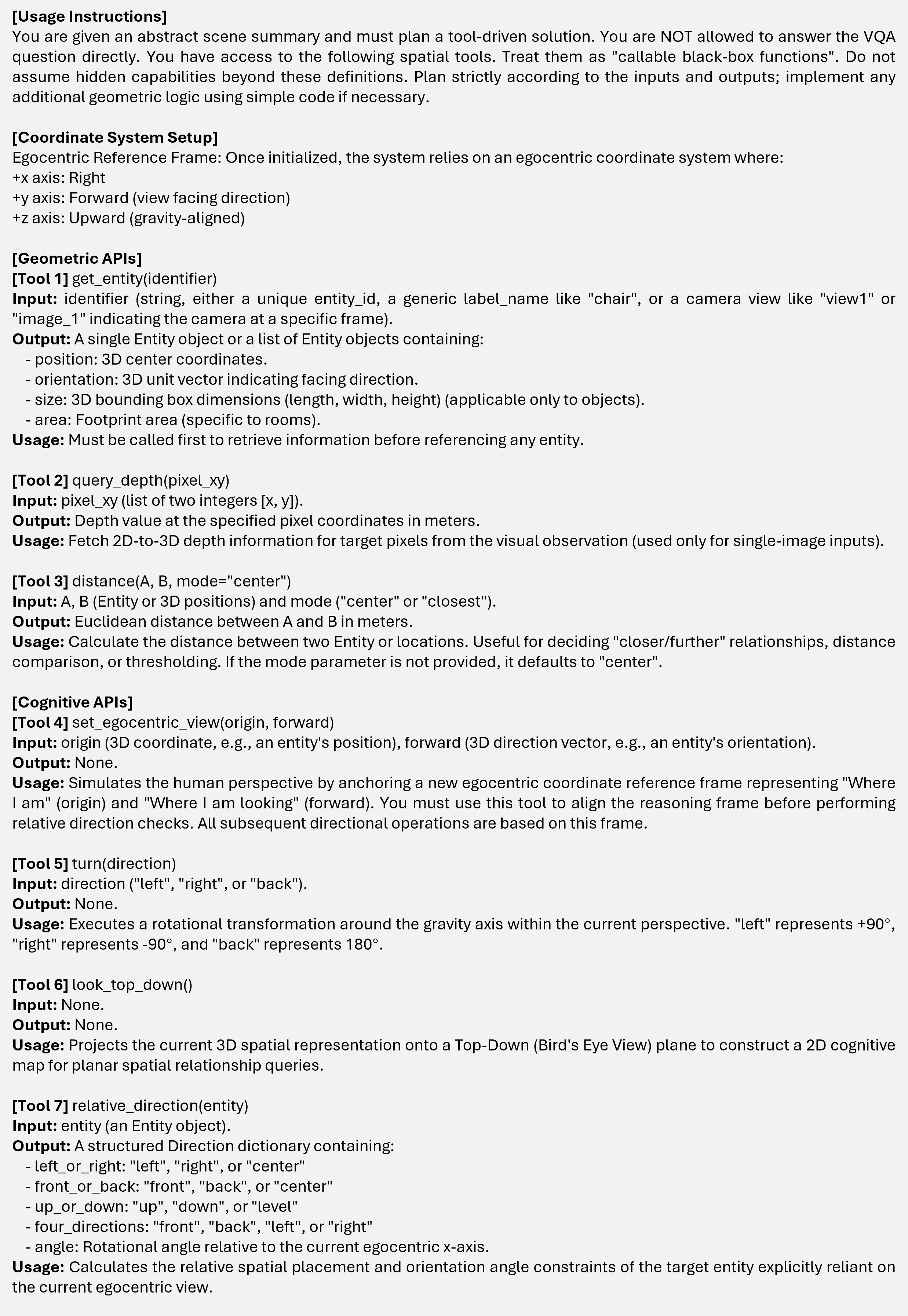}
  \caption{Prompt Template for Spatial Cognitive Tool APIs. We define explicitly the callable tools for the reasoning agent, enabling high-level cognitive programmatic logic without exposing the model to raw coordinates.}
  \label{fig:prompt_tools}
\end{figure*}

\begin{figure*}[p]
  \centering
  \includegraphics[width=\linewidth,height=0.85\textheight,keepaspectratio]{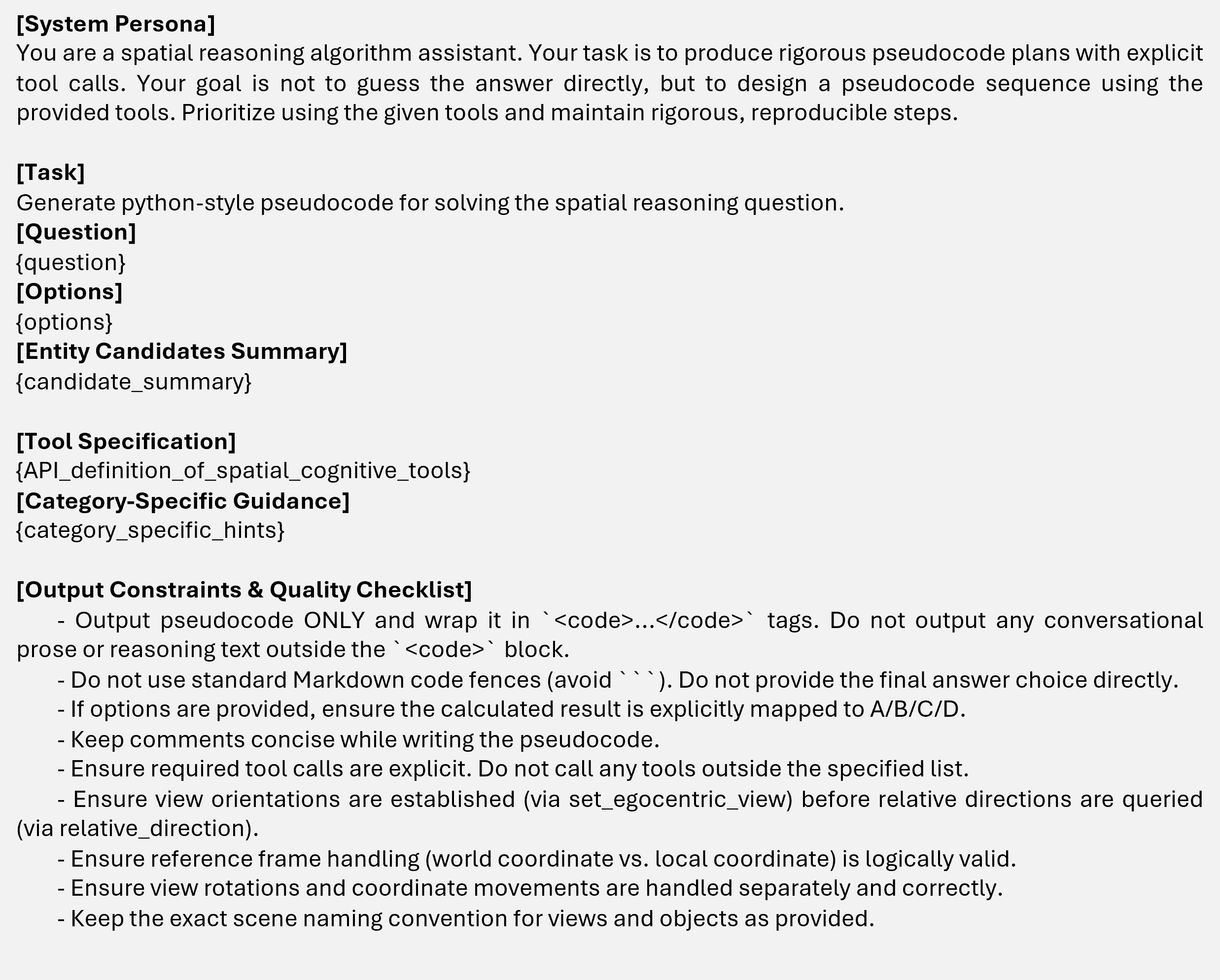}
  \caption{Prompt Template for the Spatial Reasoning Algorithm Assistant. This system prompt governs the core cognitive agent, instructing it to output strict, programmatic pseudocode that solves the spatial reasoning task step-by-step using the provided spatial APIs.}
  \label{fig:prompt_reason}
\end{figure*}

\begin{figure*}[p]
  \centering
  \includegraphics[width=\linewidth,height=0.85\textheight,keepaspectratio]{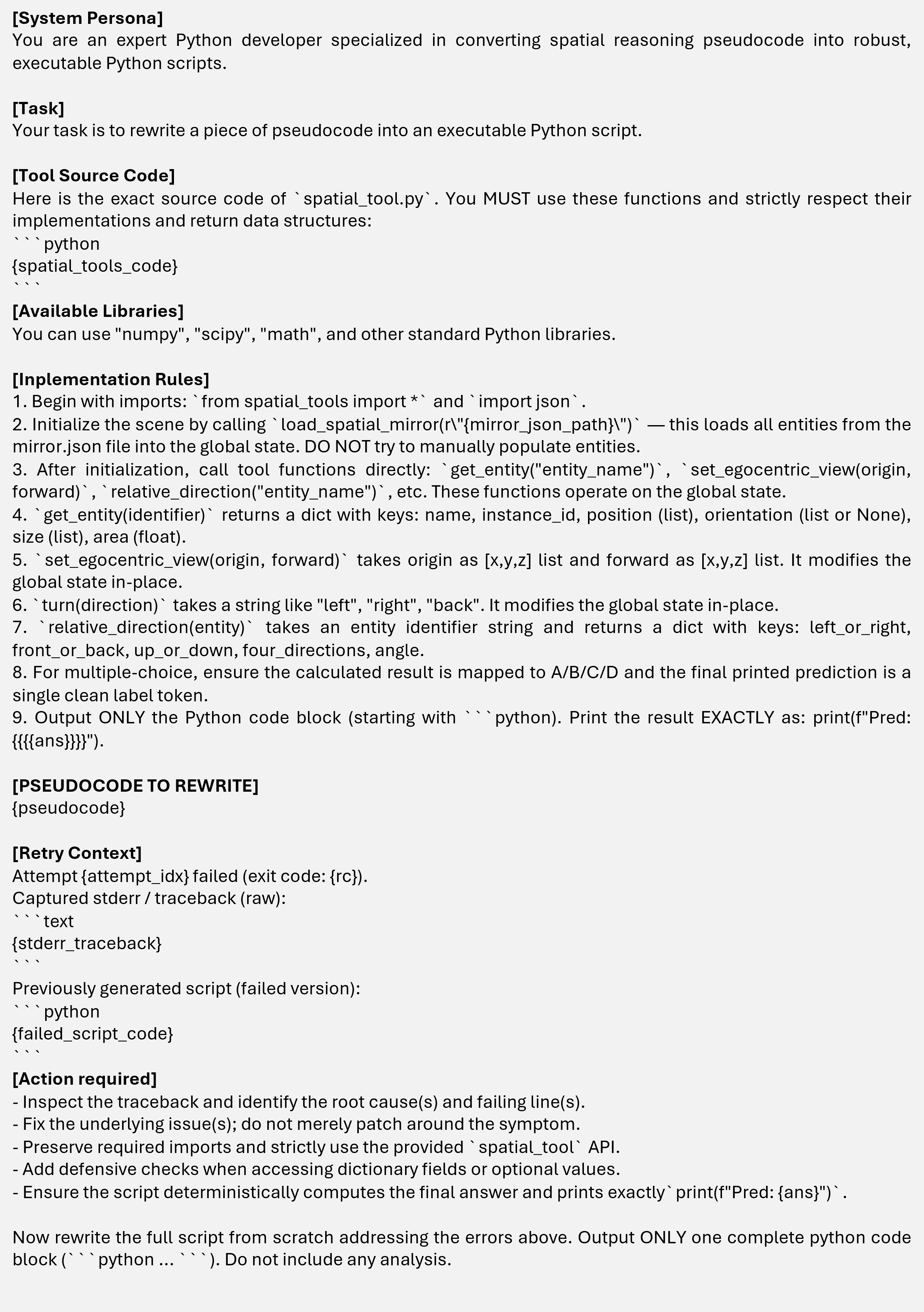}
  \caption{Prompt Template for the Code Generation Agent. This instruction template guides the deterministic code generator to translate the high-level pseudocode plan into an executable Python script, invoking the actual execution engine and safely handling the results.}
  \label{fig:prompt_code}
\end{figure*}

\end{document}